\documentclass[11pt]{article}
\usepackage[a4paper,margin=1in]{geometry}
\usepackage[T1]{fontenc}
\usepackage{lmodern,microtype}
\usepackage{amsmath,amssymb,amsthm,mathtools,booktabs,array}
\usepackage{graphicx,capt-of,needspace}
\usepackage{xurl}
\usepackage[hidelinks]{hyperref}
\newtheorem{theorem}{Theorem}[section]
\newtheorem{lemma}[theorem]{Lemma}

\newtheorem{corollary}[theorem]{Corollary}
\theoremstyle{remark}
\newcommand{\R}{\mathbb R}
\newcommand{\E}{\mathbb E}

\newcommand{\tr}{\operatorname{tr}}
\newcommand{\diam}{\operatorname{diam}}
\newcommand{\KL}{\operatorname{KL}}
\newcommand{\TV}{\operatorname{TV}}
\newcommand{\op}{\mathrm{op}}
\newcommand{\calX}{\mathcal X}
\newcommand{\calS}{\mathcal S}
\newcommand{\calC}{\mathcal C}

\allowdisplaybreaks[2]

\newcommand{\paperparagraph}[1]{\paragraph{#1.}}
\title{Separation-Dependent Inverse Stability and Minimax Calibration of Bernoulli--Gaussian Dictionaries}
\author{Guan-Ju Peng\\Department of Applied Mathematics, National Chung Hsing University} 
\date{}
\newcommand{\stabilitytitlebreak}{\texorpdfstring{\\}{\space}}
\begin{document}
\maketitle
\begin{abstract}
Recovering a generating dictionary from unlabeled noisy mixtures is a central problem in blind source separation and sparse recovery,
yet nearly coincident atoms can make calibration severely ill-conditioned.
We study how atom separation affects recovery accuracy and sample complexity, and whether the optimal rate can be attained without knowing the separation.
For fixed, known $m,n\geq2$, we observe $N$ independent mixtures in $\R^n$ of $m$ Bernoulli--Gaussian sources with unknown shared activation probability and Gaussian noise covariance.
On compact parameter classes with atom gains bounded away from zero and activation probability in $(0,1)$, a fixed finite
collection of characteristic function values (cosine means) yields a uniform inverse stability bound with exponent $1/m$.
This bound controls recovery up to column signs and permutations, even for overcomplete or rank-deficient dictionaries with repeated atoms.
We measure atom separation by the minimum pairwise Frobenius distance among the rank-one factors $d_jd_j^\top$ of the atoms $d_j$.
If admissible noise covariances include a positive definite matrix, the minimax expected estimation error over dictionaries with separation at least $\Delta$ is of order $\min\{N^{-1/(2m)},\, N^{-1/2}\Delta^{-(m-1)}\}$ uniformly for sufficiently small $\Delta>0$ and sufficiently large $N$.
Moment-matched angular dictionaries establish matching lower bounds for all procedures using the full sample.
A sharper one-sided Lipschitz bound enables a single estimator based on empirical cosine means to attain this full-sample minimax rate without knowing $\Delta$.
A confidence region built from the same features maintains uniform finite-sample coverage even at collisions and attains the same minimax rate for expected diameter at any fixed confidence level in $(1/2,1)$. 
The resulting sample complexity for worst-case expected error at most $\tau$ is of order
$\min\{\tau^{-2m},\,\tau^{-2}\Delta^{-2(m-1)}\}$
uniformly for sufficiently small $\Delta,\tau>0$;
for three sources, doubling $\Delta$ reduces the sample-size scale by a factor of $16$ when $\tau<\Delta$.
Numerical experiments at fixed recovery distance illustrate how greater separation improves distinguishability along moment-matched paths.
\end{abstract}

\section{Introduction}\label{sec:intro}
Blind dictionary calibration seeks to recover individual source
responses from noisy measurements in which several sources may be
active at once. We observe $N$ independent recordings
\begin{equation}\label{eq:intro-linear-model}
 Y_i=Dx_i+\epsilon_i,\qquad i=1,\ldots,N,
\end{equation}
where $D=[d_1,\ldots,d_m]\in\R^{n\times m}$ contains the unknown
responses, $x_i\in\R^m$ is an unobserved sparse vector of source
amplitudes, and $\epsilon_i\in\R^n$ is measurement noise. We take
$m,n\geq2$ as fixed and known.
Accurate reconstruction with sparse codes
\cite{aharon2006,mairal2010,peng2024learning} need not imply accurate
recovery of the generating dictionary
\cite{spielman2012,sunquwright2017,wuyu2018}, especially when several
sources produce nearly identical responses.

Consider two sensors monitoring vibrations from three intermittently
excited components. Column $d_j$ gives the response to a unit
excitation of component $j$. To identify active components in later
recordings, we first calibrate these responses from unlabeled mixtures
recorded during normal operation. Suppose
\[
 D_s=\begin{pmatrix}1&1&1\\1&1+s&1-s\end{pmatrix},
 \qquad 0\leq s\ll 1.
\]
Subtracting the readings cancels the first component and gives
\begin{equation}\label{eq:intro-differential}
 Y_{i,2}-Y_{i,1}
 =s(x_{i,2}-x_{i,3})+\epsilon_{i,2}-\epsilon_{i,1}.
\end{equation}
The signal in this difference shrinks linearly as $s\to0$,
making the contributions of the second and third components
increasingly difficult to distinguish in the presence of noise.
In practice, the separation between source responses is itself
unknown because the responses are precisely what we seek to
calibrate. This example motivates three questions.

\begin{enumerate}
\item How accurately can we recover the individual source
responses from $N$ independent recordings when these responses
nearly coincide?

\item How does greater separation between source responses
reduce the number of recordings needed to achieve a prescribed
calibration accuracy?

\item Can a single estimator attain the best possible recovery
rate based on the full sample without knowing the separation
in advance?
\end{enumerate}

\subsection{The inverse problem}
We model intermittent excitation by Bernoulli--Gaussian (BG)
coefficients \cite{sunquwright2017} $x_{i,j}=B_{i,j}G_{i,j}$,
where the variables
\[
 B_{i,j}\sim\mathrm{Bern}(p),\qquad
 G_{i,j}\sim\mathcal N(0,1),\qquad
 \text{and}\qquad
 \epsilon_i\sim\mathcal N_n(0,\Sigma_\epsilon)
\]
are mutually independent.
The shared activation probability $p\in(0,1)$ and noise
covariance $\Sigma_\epsilon$ are unknown.

The unit variance of $G_{i,j}$ fixes the gain scale, while symmetry
and exchangeability leave column signs and order unidentifiable.
We therefore represent the dictionary using the multiset $\calX$
of rank-one factors $X_j=d_jd_j^\top$, which retains gains,
unsigned directions, and multiplicities.
We measure separation within $D$ by
\[
 \Delta_X(D)=\min_{i\ne j}\|X_i-X_j\|_F.
\]
In the sensor example, the minimum factor separation
$\Delta_X(D_s)$ scales approximately linearly with $s$.
At $s=0$, all three components produce identical sensor
responses, so the same rank-one factor appears three times
in $\calX$.

Let $P_\vartheta$ denote the distribution of a single recording $Y$
under $\vartheta=(D,p,\Sigma_\epsilon)$.
The mapping $\vartheta\mapsto P_\vartheta$ defines the forward
map of our calibration problem.

The difference in Equation~\eqref{eq:intro-differential} is
one particular linear combination of the two sensor readings.
To examine the information available from both sensors jointly,
we consider arbitrary linear combinations $\omega^\top Y$.
A convenient way to characterize their distributions is through
the characteristic function of $Y$. By symmetry, it reduces to
the cosine mean
\[
 b_\omega(\vartheta)=\E_\vartheta\cos(\omega^\top Y).
\]
Independence of the sources and noise gives a product
representation in which each factor $X_j$ enters separately
through $\omega^\top X_j\omega$
(Equation~\eqref{eq:suppcf}). Since cosine is bounded,
these means can be estimated from finite samples with explicit
concentration guarantees.

Returning to the sensor example, replacing $s$ by $-s$ swaps
the last two columns of $D_s$ and preserves the observation
distribution by exchangeability of the source amplitudes.
For fixed $p$, $\Sigma_\epsilon$, and $\omega$, the cosine mean
is even in $s$ and smooth by Equation~\eqref{eq:suppcf}.
Consequently, although each of the last two columns moves a
distance $s$ from its position at $s=0$, the corresponding
cosine mean changes by only $O(s^2)$.

This loss of sensitivity illustrates a difficulty in recovering
nearly coincident responses from cosine means.
It remains unclear, however, whether other statistics could
distinguish these responses more accurately.
Many existing recovery guarantees exclude collisions through
rank or incoherence assumptions
\cite{sunquwright2017,wuyu2018,goyal2014fourier,sun2025}.

Answering the three questions above therefore requires both
a quantitative understanding of how errors in cosine means
propagate to dictionary recovery and a characterization of
the best accuracy achievable from the full observations.

\subsection{Contributions}
We address the three questions in turn under the compactness
and gain assumptions of Section~\ref{sec:model}.
We allow overcomplete and rank-deficient dictionaries with
repeated atoms. To measure recovery error, we match the factors
of two dictionaries one to one so as to minimize the largest
Frobenius distance between matched factors. We denote this
minimum by $\rho_X$ (Equation~\eqref{eq:metric}).

\begin{enumerate}

\item\label{contrib:inverse}
\textbf{Inverse stability and recovery accuracy near collisions.}
We show that a fixed finite collection of cosine means identifies
$\calX$ and $p$, even when several atoms coincide.
Let $\delta_b$ denote the largest absolute difference between
the corresponding cosine means of two admissible models.
We establish the inverse stability bound
\[
 \rho_X\leq C\delta_b^{1/m},
\]
where $C$ is independent of the separation between atoms.
Since empirical cosine means concentrate around their population
values at rate $N^{-1/2}$, this bound yields an expected
recovery error of order at most $N^{-1/(2m)}$.

When a positive definite noise covariance is admissible,
we prove that no estimator can improve this worst-case rate,
even with access to the full sample.
To establish the matching lower bound, we construct pairs
of planar dictionaries whose column angles have identical
power sums through degree $m-1$.
For example, when $m=3$, the two angle triples have the
same sum and sum of squares.
As a result, the Taylor expansions of the two observation
densities in the angular scale agree through order $m-1$.
This agreement makes the two dictionaries statistically
difficult to distinguish. For two sensors and three sources,
the minimax expected recovery error over all admissible dictionaries
without a separation constraint is therefore of order $N^{-1/6}$.

\item\label{contrib:lower}
\textbf{Separation-dependent minimax rates and sample complexity.}
Greater separation improves the stability of dictionary recovery.
For a true model $\vartheta$ with dictionary $D$ satisfying
$\Delta_X(D)>0$ and any admissible competing model $\vartheta'$,
we establish the sharper bound
\[
 \rho_X\leq C\min\left\{\delta_b^{1/m},\,
                  \frac{\delta_b}{\Delta_X(D)^{m-1}}\right\}.
\]
When $\delta_b\leq\Delta_X(D)^m$, the recovery error is bounded
linearly in the error of the cosine means, with an amplification
factor of at most $C/\Delta_X(D)^{m-1}$.

Under the same noise assumption, matching lower bounds show
that over dictionaries with $\Delta_X(D)\geq\Delta$, the
minimax expected recovery error is of order
\[
 \min\bigl\{N^{-1/(2m)},\,N^{-1/2}\Delta^{-(m-1)}\bigr\}
\]
uniformly for sufficiently small $\Delta>0$ and sufficiently
large $N$.
When $\Delta\leq N^{-1/(2m)}$, the recovery rate remains
$N^{-1/(2m)}$. We refer to this as the near-collision regime.
When $\Delta>N^{-1/(2m)}$, the rate improves to
$N^{-1/2}\Delta^{-(m-1)}$.
In this separated regime, we recover the parametric rate
$N^{-1/2}$ for fixed positive separation.
The same minimax rates hold for targets that discard gains,
multiplicities, or both.

For two sensors and three sources, the minimax rate improves
from $N^{-1/6}$ to
$N^{-1/2}\Delta^{-2}$ when $\Delta>N^{-1/6}$.
Consequently, for sufficiently small $\tau>0$, the number of
recordings required to achieve a worst-case expected recovery
error of at most $\tau$ is of order $\tau^{-6}$ without a
separation constraint and $\tau^{-2}\Delta^{-4}$ when $\Delta>0$
is sufficiently small and $\tau<\Delta$
(Equation~\eqref{eq:sep-sample-complexity}).

Halving the target error thus multiplies the sample-size
scale by $64$ without a separation constraint, but only by
$4$ at fixed separation in the separated regime.
Conversely, doubling the guaranteed separation reduces the
sample-size scale by a factor of $16$ in this regime.
These results quantify the potential gains from sensor
placements that better separate the component responses.

\item\label{contrib:adaptive}
\textbf{Adaptive estimation and honest confidence regions.}
Under the same noise assumption, a single estimator based
on finitely many empirical cosine means attains the
full-sample minimax rates in both regimes without knowing
or estimating the separation in advance.
We construct this estimator by minimizing the discrepancy
between population and empirical cosine means over a finite set
of admissible models whose population features form an
$N^{-1/2}$-net.

The key to this adaptivity is that the sharper inverse
stability bound requires separation only of the true
dictionary $D$. The competing dictionary $D'$ may contain
repeated atoms. Thus, whenever the true dictionary is
separated, the estimator benefits from the sharper bound
without imposing any separation constraint on the fitted
dictionary.

The same argument allows us to construct an adaptive
confidence region by retaining the factor multisets of
all admissible models whose population cosine means lie
within a simultaneous confidence band.
The region maintains uniform coverage for every $N$,
even at collisions and under singular noise covariance.
When a positive definite noise covariance is admissible,
its expected diameter attains the same minimax rates as
the estimation error at any fixed confidence level
in $(1/2,1)$.

\end{enumerate}

Section~\ref{sec:numerical} illustrates the loss of statistical
distinguishability caused by moment cancellation and the
improvement gained from greater factor separation at a fixed
recovery distance.

\subsection{Related work}

\paperparagraph{Blind identification}
Calibrating the sensor responses amounts to identifying the mixing
matrix $D_s$ in noisy independent component analysis (ICA)
\cite{comon2004,erikssonkoivunen2004,wang2024}. For every $s>0$,
the columns are pairwise nonproportional, so
Forr\'e~\cite[Theorem~5.5]{forre2026} guarantees that the full
observation law identifies their directions. However, this gives no
finite-sample rate as $s\to0$, and the assumption fails at $s=0$.
Among characteristic-function methods for ICA \cite{comonrajih2006},
Fourier PCA \cite{goyal2014fourier} imposes a rank condition that
excludes repeated columns.

Xiao et al.~\cite{xiao2026} study the sample complexity of estimating
a common rotation of equally spaced columns as $m$ grows. We fix $m$
and quantify how separation affects recovery of the entire dictionary.

\paperparagraph{Sparse dictionary learning and calibration}
For small $s$, the nearly parallel columns of $D_s$ violate standard
incoherence conditions \cite{arora2014,gribonval2010}.
Jung, Eldar, and G\"ortz~\cite{jung2016} derive minimax lower bounds
for squared Frobenius loss over normalized dictionaries near a
reference dictionary, assuming known coefficient and noise laws.
We quantify how collisions affect minimax risk under $\rho_X$,
allowing unequal gains and unknown $p$ and $\Sigma_\epsilon$.

Peng~\cite{peng2026} combines calibration and deployment data to
resolve active directions within a prescribed coherent block.
In our sensor example, we seek to recover all three responses
up to signs and permutation from calibration data alone, before
observing a new recording.

\paperparagraph{Finite mixtures and nonregular estimation}
In our example, three factors generate up to eight Gaussian
components with weights governed by $p$. Near component collisions,
moment cancellation can slow estimation
\cite{heinrich2018,honguyen2016,honguyen2019}. For Gaussian location
mixtures, Wu and Yang~\cite[Theorem~2]{wu2020} derive rates adaptive
to cluster separation. Nguyen et
al.~\cite[Theorem~1 and Corollary~1]{nguyen2026separation} quantify
how separation and weights affect estimation with known common
covariance. For centered Gaussian mixtures, Blomenhofer et
al.~\cite{blomenhofer2023} study generic identifiability from moments.

Our rate depends on factor separation, which need not imply component
separation. Consider four columns forming two orthonormal bases
of $\R^2$ with no common ray. Activating either basis gives
covariance $\Sigma_\epsilon+I_2$. Rotating one column slightly makes
the covariances distinct but arbitrarily close. Since $\Delta_X(D)$
stays bounded away from zero, Theorem~\ref{thm:separation}(ii)
still gives an $O(N^{-1/2})$ estimation bound.

\paperparagraph{Moment inversion and inverse stability}
The dependence of recovery accuracy on source spacing also arises
in super-resolution, where Batenkov, Goldman, and
Yomdin~\cite{batenkov2021superresolution} quantify how closely
spaced point sources can be localized from noisy, band-limited
Fourier data.

In our sensor example, the source of this instability can be seen
through polynomial root recovery. For any direction $v$, the first
three power sums of $a_j=(v^\top d_j)^2$ determine a monic cubic
with roots $a_1,a_2,a_3$ \cite{batenkov2014,melanova2024}.
Classical root perturbation bounds suggest the exponent $1/m$
for $m$ sources \cite{beauzamy1999}.

The difficulty is that the BG cumulants need not reveal consecutive
power sums. At $p=1/2$, for example, the sixth cumulant of $v^\top Y$
vanishes regardless of $\sum_j a_j^3$
(Equation~\eqref{eq:cum}). We therefore establish stability for
nonconsecutive powers in Section~\ref{sec:upper} and use the resulting
modulus of continuity to bound minimax risk \cite{donoho1994}.
\section{Model, targets, and main results}\label{sec:model}

\subsection{The forward map}

We now formalize the calibration problem introduced in Section~\ref{sec:intro}.
For fixed, known $m,n\geq2$, we observe $N$ independent copies
$Y_1,\ldots,Y_N$ of $Y$. Substituting the Bernoulli--Gaussian
coefficients into Equation~\eqref{eq:intro-linear-model} gives
\begin{subequations}
\begin{equation}\label{eq:model}
 Y=\sum_{j=1}^m d_jB_jG_j+\epsilon,
 \qquad d_j=g_jr_j,\quad \|r_j\|_2=1.
\end{equation}
The activations $B_j\sim\mathrm{Bern}(p)$, amplitudes
$G_j\sim\mathcal N(0,1)$, and noise
$\epsilon\sim\mathcal N_n(0,\Sigma_\epsilon)$ are mutually independent.
For $\vartheta=(D,p,\Sigma_\epsilon)$, let $P_\vartheta$ denote the
law of $Y$. By symmetry, its characteristic function is real.
Conditioning on the activations gives, for $\omega\in\R^n$,
\begin{equation}\label{eq:suppcf}
 b_\omega(\vartheta)=\E_\vartheta\cos(\omega^\top Y)
 =e^{-\omega^\top\Sigma_\epsilon\omega/2}
 \prod_{j=1}^m\bigl[1-p+p e^{-\omega^\top X_j\omega/2}\bigr],
 \qquad X_j=d_jd_j^\top.
\end{equation}
\end{subequations}
Each source enters through $\omega^\top X_j\omega=(\omega^\top d_j)^2$.
We seek the multiset of $m$ rank-one factors from finitely many
empirical cosine means, with $p$ and $\Sigma_\epsilon$ unknown.

With $g_j=\|d_j\|_2$, the parameter space $\Theta$ consists of all
triples $(D,p,\Sigma_\epsilon)$ satisfying
\[
 g_-\leq g_j\leq g_+\quad(1\leq j\leq m),\qquad
 p\in\mathcal P,\qquad \Sigma_\epsilon\in\calS.
\]
The bounds $0<g_-\leq g_+<\infty$ are fixed.
The sets $\mathcal P\subset(0,1)$ and $\calS$ are nonempty and
compact, so $\Theta$ is compact.
All matrices in $\calS$ are positive semidefinite, and
$\Lambda=\sup_{\Sigma\in\calS}\|\Sigma\|_{\op}<\infty$.

The lower gain bound excludes sources with vanishing responses,
while compactness of $\mathcal P\subset(0,1)$ keeps the activation
probability away from both zero and one.
We impose no positive lower bound on the separation between atoms
or on the eigenvalues of the noise covariance.
Thus, we allow rank-deficient dictionaries, repeated atoms,
and correlated or singular Gaussian noise.
We use $\asymp$ for two-sided bounds up to positive
multiplicative constants.

\subsection{Calibration targets and metrics}

We measure the error between factor multisets
$\calX(\vartheta)=\{\!\{X_1,\ldots,X_m\}\!\}$ by the
\emph{bottleneck distance}, the smallest maximum error over all pairings,
\begin{equation}\label{eq:metric}
 \rho_X(\calX,\calX')
 =\min_{\pi\in\mathfrak S_m}
 \max_{1\leq j\leq m}
 \|X_j-X'_{\pi(j)}\|_F,
\end{equation}
where $\mathfrak S_m$ is the permutation group on $m$ indices.
As in phase retrieval \cite[Proposition~3.1]{balanzou2016}, the
rank-one representation removes the sign ambiguity.
The corresponding column error up to signs and permutations is
\[
 \rho_D(D,D')=\min_{\pi\in\mathfrak S_m}\max_{1\leq j\leq m}
 \min_{\sigma\in\{-1,1\}}\|d_j-\sigma d'_{\pi(j)}\|_2.
\]
For columns $d,d'$ with norms in $[g_-,g_+]$, choose the minimizing
sign $\sigma$ and set $u=d-\sigma d'$ and $v=d+\sigma d'$.
Then $\sigma d^\top d'\geq0$, so $\sqrt{2}g_-\leq\|v\|_2\leq2g_+$.
Since $dd^\top-d'(d')^\top=(uv^\top+vu^\top)/2$, we have
\[
 \|dd^\top-d'(d')^\top\|_F^2
 =\tfrac12\bigl(\|u\|_2^2\|v\|_2^2+(u^\top v)^2\bigr).
\]
Cauchy--Schwarz and optimal matching give the equivalence
\begin{equation}\label{eq:dictmetric_equiv}
 g_-\rho_D(D,D')\leq\rho_X(\calX,\calX')\leq 2g_+\rho_D(D,D').
\end{equation}
Consequently, any recovery rate established for the factor
multiset under $\rho_X$ also applies to the generating
dictionary under $\rho_D$, up to multiplicative constants.

We distinguish the error $\rho_X$ \emph{between} dictionaries from
the separation $\Delta_X$ \emph{within} one dictionary.
For $\Delta\geq0$, we define
\begin{equation}\label{eq:factor-gap}
 \Delta_X(D)=\min_{i\ne j}\|X_i-X_j\|_F,\qquad
 \Theta_\Delta=\{\vartheta\in\Theta:\Delta_X(D)\geq\Delta\}.
\end{equation}
The class threshold $\Delta$ may be smaller than the actual
separation $\Delta_X(D)$. Continuity of $\Delta_X$ makes each
$\Theta_\Delta$ compact, with $\Theta_0=\Theta$.

\paperparagraph{Other calibration targets}
Different calibration tasks may require different levels
of information about the generating dictionary.
For example, identifying the directions of source responses
may suffice when their gains are irrelevant to subsequent
source localization. Likewise, if only distinct response
directions are of interest, their multiplicities may be
discarded. We therefore consider three additional calibration
targets.

The projector $X_j/\tr X_j=r_jr_j^\top$ onto $\operatorname{span}(r_j)$
represents the ray $[r_j]=\{r_j,-r_j\}$. Proportional columns of
unequal gain have distinct factors but share a ray. For ray multisets,
we match as in Equation~\eqref{eq:metric} using the chordal distance
\[
 d_{\rm pr}([r],[r'])
 =\sqrt{1-(r^\top r')^2}
 =\frac{1}{\sqrt{2}}\|rr^\top-r'r'^\top\|_F.
\]
Discarding multiplicities gives a set of factors or rays. We use
the Hausdorff distance, the largest distance from a point of either
set to its nearest neighbor in the other (Table~\ref{tab:targets}).
Each target map $T:\Theta\to T(\Theta)$ is continuous, so $T(\Theta)$
is compact under its metric $\rho_T$. Write
$M_T=\diam_{\rho_T}(T(\Theta))$.

\begin{table}[!htb]
\centering
\caption{Calibration targets. Parentheses give the metric on
individual factors or rays.}
\label{tab:targets}
\smallskip
\begin{tabular}{llll}
\toprule
\textbf{Calibration target} &
\textbf{Gains} &
\textbf{Multiplicity} &
\textbf{Metric} \\
\midrule
Factor multiset & Retained & Retained
& Bottleneck ($\|\cdot\|_F$) \\
Ray multiset & Discarded & Retained
& Bottleneck ($d_{\rm pr}$) \\
Factor set & Retained & Discarded
& Hausdorff ($\|\cdot\|_F$) \\
Ray set & Discarded & Discarded
& Hausdorff ($d_{\rm pr}$) \\
\bottomrule
\end{tabular}
\end{table}

\subsection{Statistical criteria for calibration}

We consider all measurable procedures based on $Y_1,\ldots,Y_N$.
For estimators taking values in $T(\Theta)$, the minimax expected
error is
\begin{equation}\label{eq:estrisk}
 R^{\rm est}_{N,T}
 =\inf_{\widehat T_N}\sup_{\vartheta\in\Theta}
 \E_\vartheta\rho_T(\widehat T_N,T(\vartheta)).
\end{equation}
For a confidence region $\calC_N\subseteq T(\Theta)$, we require
its diameter and each event $\{t\in\calC_N\}$, $t\in T(\Theta)$,
to be measurable. The region is \emph{honest} at level $1-\alpha$
for $0<\alpha<1$ if
\begin{equation}\label{eq:honest}
 \inf_{\vartheta\in\Theta}
 P_\vartheta^{\otimes N}
 \bigl\{T(\vartheta)\in\calC_N\bigr\}
 \geq1-\alpha.
\end{equation}
Reporting $T(\Theta)$ guarantees coverage one. We therefore
measure resolution by the diameter of $\calC_N$, taking
$\diam_{\rho_T}(\emptyset)=0$. The minimax expected diameter is
\begin{equation}\label{eq:risk}
 \mathfrak R_{N,T}(\alpha)
 =\inf_{\calC_N\text{ honest}}
 \sup_{\vartheta\in\Theta}
 \E_\vartheta\diam_{\rho_T}(\calC_N).
\end{equation}

For nonempty $\Theta_\Delta$, restrict both suprema and the coverage
requirement in Equations~\eqref{eq:estrisk}--\eqref{eq:risk}
to $\Theta_\Delta$.
Denote the resulting risks by $R^{\rm est}_{N,T}(\Theta_\Delta)$ and
$\mathfrak R_{N,T}(\alpha;\Theta_\Delta)$, with
$\widehat T_N\in T(\Theta)$ and $\calC_N\subseteq T(\Theta)$
as before.

In defining these minimax risks, we allow procedures to use
the full sample and to know the separation threshold $\Delta$
in advance. These risks therefore provide benchmarks against
which we evaluate procedures that have no prior knowledge
of separation.

For a prescribed calibration accuracy $\tau>0$ and nonempty
$\Theta_\Delta$, we define
\begin{equation}\label{eq:sample-complexity-definition}
 N_{\star,T}(\tau,\Delta)
 =\min\left\{N\geq1:
 R^{\rm est}_{N,T}(\Theta_\Delta)\leq\tau\right\},
\end{equation}
with the convention that the minimum of the empty set is
infinite. This quantity gives the smallest number of independent
recordings needed to guarantee a worst-case expected recovery
error of at most $\tau$ over $\Theta_\Delta$.

\subsection{Main results}

We first establish how accurately the calibration targets can
be recovered from approximate knowledge of finitely many cosine
means. We then use these stability bounds to construct an
estimator and a confidence region that adapt to unknown
separation. Finally, we establish their minimax optimality
and determine the sample size required for a prescribed
calibration accuracy.

\subsubsection{Inverse stability from finite cosine means}
For fixed frequencies $\omega_1,\ldots,\omega_J\in\R^n$, define
the population and empirical feature vectors $b(\vartheta)$
and $\widehat b$ by
\[
 b_\ell(\vartheta)=b_{\omega_\ell}(\vartheta),\qquad
 \widehat b_\ell=\frac{1}{N}\sum_{i=1}^N
 \cos(\omega_\ell^\top Y_i),
 \qquad \ell=1,\ldots,J.
\]
For $\vartheta=(D,p,\Sigma_\epsilon)$ and
$\vartheta'=(D',p',\Sigma'_\epsilon)$ in $\Theta$, we write
\[
 \delta_b=\|b(\vartheta)-b(\vartheta')\|_\infty.
\]
Our first theorem bounds the distance between calibration
targets in terms of $\delta_b$.

\begin{theorem}[Uniform and separation-dependent inverse stability]
\label{thm:main}
There exists an explicit finite frequency bank, independent
of $N$ and the data, for which the following statements hold
simultaneously for all four targets in Table~\ref{tab:targets}.

\begin{enumerate}

\item[\emph{(i)}] \textbf{Uniform inverse stability.}
There exist constants $C_T,C_p>0$ such that for all
$\vartheta,\vartheta'\in\Theta$, 
\begin{equation}\label{eq:inverse}
 \rho_T\bigl(T(\vartheta),T(\vartheta')\bigr)
 \leq C_T\delta_b^{1/m},
 \qquad |p-p'|\leq C_p\delta_b.
\end{equation}

\item[\emph{(ii)}] \textbf{One-sided inverse stability.}
For $\vartheta,\vartheta'\in\Theta$ with $\Delta_X(D)>0$,
\begin{equation}\label{eq:sep-inverse}
 \rho_T\bigl(T(\vartheta),T(\vartheta')\bigr)
 \leq C\min\left\{\delta_b^{1/m},\,
             \frac{\delta_b}{\Delta_X(D)^{m-1}}\right\}.
\end{equation}
The competing dictionary $D'$ may have repeated atoms.
The constant $C$ is uniform over all such pairs, including
as $\Delta_X(D)\to0$.

\end{enumerate}
\end{theorem}

Setting $\delta_b=0$ in Equation~\eqref{eq:inverse} shows that
the population cosine means identify the factor multiset and
the shared activation probability, even at collisions.
For $\Delta_X(D)>0$, the two terms in
Equation~\eqref{eq:sep-inverse} agree at
$\delta_b=\Delta_X(D)^m$.
Below this scale, the recovery error is bounded linearly in
the feature error. Importantly, this improvement requires
separation only of the true dictionary, allowing us to search
over the entire parameter space without imposing a separation
constraint on candidate dictionaries.

\subsubsection{Adaptive estimation and confidence regions}
Since empirical cosine means concentrate around their population
values at rate $N^{-1/2}$, Theorem~\ref{thm:main} suggests two
recovery regimes. To describe them, we define
\begin{equation}\label{eq:sep-rate-function}
 r_N(\Delta)=
 \begin{cases}
 N^{-1/(2m)}, & 0\leq\Delta\leq N^{-1/(2m)},\\
 N^{-1/2}\Delta^{-(m-1)}, & \Delta>N^{-1/(2m)}.
 \end{cases}
\end{equation}
For $\Delta>0$, this gives
\[
 r_N(\Delta)
 =\min\{N^{-1/(2m)},\,N^{-1/2}\Delta^{-(m-1)}\}.
\]

We construct a point estimator by minimizing the discrepancy
between empirical and population cosine means.
For each $N$, fix before observing the data a finite ordered
collection $\vartheta_1,\ldots,\vartheta_{L_N}\in\Theta$
such that $\{b(\vartheta_j)\}_{j=1}^{L_N}$ forms an
$N^{-1/2}$-net of $b(\Theta)$ in the sup norm.
Such a collection exists by compactness of $\Theta$ and
continuity of $b$.
We define
\begin{equation}\label{eq:min-distance-estimator}
 \widehat\vartheta_N
 \in\arg\min_{\vartheta\in
 \{\vartheta_1,\ldots,\vartheta_{L_N}\}}
 \|b(\vartheta)-\widehat b\|_\infty,
 \qquad
 \widehat T_N=T(\widehat\vartheta_N),
\end{equation}
breaking ties by choosing the first minimizer.

To construct a confidence region, we retain all admissible
models whose population cosine means lie within a simultaneous
confidence band around $\widehat b$.
For $\alpha\in(0,1)$, we set
\begin{equation}\label{eq:radius}
 h_N=\sqrt{\frac{2\log(2J/\alpha)}{N}},
 \qquad
 \widehat\Theta_N
 =\bigl\{\vartheta\in\Theta:
 \|b(\vartheta)-\widehat b\|_\infty\leq h_N\bigr\},
\end{equation}
and define
\[
 \calC_N=T(\widehat\Theta_N).
\]
Both procedures use the frequency bank of Theorem~\ref{thm:main}
and require no knowledge of the separation.

\begin{theorem}[Adaptive estimation and honest confidence regions]
\label{thm:separation}
For each target $T$ in Table~\ref{tab:targets}, the estimator
$\widehat T_N$ and confidence region $\calC_N$ satisfy the
following guarantees for every $N\geq1$.

\begin{enumerate}

\item[\emph{(i)}] \textbf{Uniform finite-sample coverage.}
For every $\alpha\in(0,1)$, the confidence region $\calC_N$
is honest at level $1-\alpha$ over $\Theta$, that is,
\begin{equation}\label{eq:uniform-coverage}
 \inf_{\vartheta\in\Theta}
 P_\vartheta^{\otimes N}
 \bigl\{T(\vartheta)\in\calC_N\bigr\}
 \geq1-\alpha.
\end{equation}

\item[\emph{(ii)}] \textbf{Adaptive estimation.}
For every $\vartheta\in\Theta$, 
\begin{equation}\label{eq:sep-adapt-est}
 \E_\vartheta\rho_T\bigl(\widehat T_N,T(\vartheta)\bigr)
 \leq C r_N\bigl(\Delta_X(D)\bigr).
\end{equation}

\item[\emph{(iii)}] \textbf{Adaptive confidence diameter.}
For every $\alpha\in(0,1)$ and every sample,
\begin{equation}\label{eq:diam}
 \diam_{\rho_T}(\calC_N)
 \leq\min\bigl\{M_T,\,C_T(2h_N)^{1/m}\bigr\}.
\end{equation}
Moreover, for every $\vartheta\in\Theta$,
\begin{equation}\label{eq:sep-adapt-conf}
 \E_\vartheta\diam_{\rho_T}(\calC_N)
 \leq C_\alpha r_N\bigl(\Delta_X(D)\bigr).
\end{equation}

\end{enumerate}
The constants $C$ and $C_\alpha$ are independent of
$\vartheta$ and $N$.
\end{theorem}

Theorem~\ref{thm:separation} shows that both the estimation
error and the expected confidence diameter depend on the
actual separation $\Delta_X(D)$ of the generating dictionary.
Neither procedure needs to know or estimate this quantity
in advance. The guarantees remain valid at collisions and
under singular noise covariance.

\subsubsection{Minimax optimality}
We next determine whether access to the full sample or prior
knowledge of the separation threshold allows more accurate
calibration. The following theorem establishes matching lower
bounds for both estimation and honest confidence regions.

\begin{theorem}[Sharp minimax rates for dictionary calibration]
\label{thm:minimax}
Suppose that $\calS$ contains a positive definite matrix.
There exist $\Delta_0>0$ and an integer $N_0\geq1$ such that,
for each target $T$ in Table~\ref{tab:targets}, uniformly over
$0\leq\Delta\leq\Delta_0$ and $N\geq N_0$, we have
\begin{align}
 R^{\rm est}_{N,T}(\Theta_\Delta)
 &\asymp r_N(\Delta),
 \label{eq:sep-est-minimax}\\
 \mathfrak R_{N,T}(\alpha;\Theta_\Delta)
 &\asymp r_N(\Delta),
 \label{eq:sep-conf-minimax}
\end{align}
where the second relation holds for any fixed
$\alpha\in(0,1/2)$.
The comparison constants are independent of $N$ and $\Delta$.
\end{theorem}

Since $r_N$ is nonincreasing,
$r_N(\Delta_X(D))\leq r_N(\Delta)$ on $\Theta_\Delta$.
Consequently, the estimator and confidence region of
Theorem~\ref{thm:separation} attain the full-sample minimax
rates of Theorem~\ref{thm:minimax} simultaneously over these
classes using only the empirical cosine means, without
knowing $\Delta$.

In particular, setting $\Delta=0$ gives the unrestricted
minimax rates, for $N\geq N_0$ and any fixed $\alpha\in(0,1/2)$, we have
\begin{equation}\label{eq:rate}
 R^{\rm est}_{N,T}
 \asymp\mathfrak R_{N,T}(\alpha)
 \asymp N^{-1/(2m)}.
\end{equation}
For fixed $\Delta\in(0,\Delta_0]$, both rates improve to the
parametric order $N^{-1/2}$ (with comparison constants depending
on $\Delta$).
The same rates hold for all four calibration targets.
Thus, discarding gains, multiplicities, or both does not
improve the worst-case recovery rate.

\subsubsection{Sample complexity}
Theorem~\ref{thm:minimax} characterizes the best attainable
accuracy for a given number of recordings. Conversely, we can
determine how many recordings are needed to achieve a prescribed
accuracy by inverting the minimax rate.

\begin{corollary}[Separation-dependent sample complexity]
\label{cor:sample-complexity}
Under the assumptions of Theorem~\ref{thm:minimax}, for each
target $T$ in Table~\ref{tab:targets}, we have
\begin{equation}\label{eq:sep-sample-complexity}
 N_{\star,T}(\tau,\Delta)
 \asymp
 \tau^{-2}\bigl(\max\{\Delta,\tau\}\bigr)^{-2(m-1)}
\end{equation}
uniformly for $0\leq\Delta\leq\Delta_0$ and sufficiently
small $\tau>0$.

For any fixed confidence level $1-\alpha\in(1/2,1)$, the same
sample-size order is necessary and sufficient to achieve a
worst-case expected confidence diameter of at most $\tau$ over
$\Theta_\Delta$ with honest coverage on $\Theta_\Delta$,
uniformly for $0\leq\Delta\leq\Delta_0$ and sufficiently small
$\tau>0$ (with constants and the threshold on $\tau$ possibly
depending on $\alpha$).
\end{corollary}

When $\Delta\leq\tau$, the required sample size is of order
$\tau^{-2m}$. When $\Delta>\tau$, it is of order
$\tau^{-2}\Delta^{-2(m-1)}$.
In the latter regime, the sample-size scale is smaller than
$\tau^{-2m}$ by a factor of $(\Delta/\tau)^{2(m-1)}$.

\subsubsection{From stability to resolution}
\begin{figure}[!htb]
 \centering
 \includegraphics[width=\linewidth]{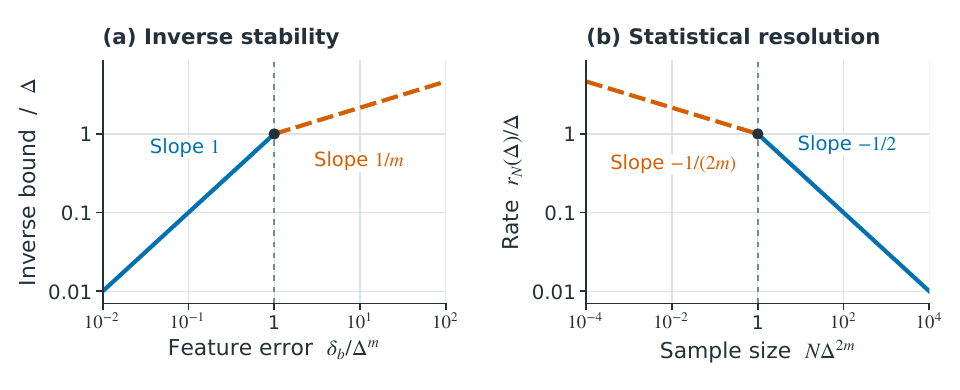}
 \caption{Transition scales for $m=3$ and $\Delta>0$ on logarithmic
 axes, with constants omitted. (a) For $\Delta_X(D)=\Delta$, the
 inverse bound divided by $\Delta$ is linear below
 $\delta_b=\Delta^m$. (b) The normalized rate $r_N(\Delta)/\Delta$
 changes from slope $-1/(2m)$ to $-1/2$ at $N\Delta^{2m}=1$.}
 \label{fig:transition}
\end{figure}

The transition between the two recovery regimes has a direct
interpretation in terms of inverse stability.
According to Equation~\eqref{eq:sep-inverse}, the sharper
linear bound applies when the feature error falls below
$\Delta_X(D)^m$. At the class threshold $\Delta>0$, equating
$\Delta^m$ with the sampling scale $N^{-1/2}$ gives the
transition
\[
 N\Delta^{2m}=1.
\]
Figure~\ref{fig:transition} illustrates this relationship
for $m=3$.
When $N\Delta^{2m}\leq1$, the worst-case recovery rate is
governed by the uniform H\"older bound.
When $N\Delta^{2m}>1$, the separation-dependent Lipschitz
bound gives a sharper guarantee. For fixed
$\Delta\in(0,\Delta_0]$, the minimax recovery error
then decays at the parametric rate $N^{-1/2}$.

Section~\ref{sec:frame} uses $Q=4m(n-1)+1$ directions and $2K-1$
radial frequencies per direction, where $K=2^m$ is the number of
activation patterns. The construction therefore uses
\begin{equation}\label{eq:count}
 J=(2^{m+1}-1)\bigl[4m(n-1)+1\bigr]
\end{equation}
cosine means.
For the vibration example with two sensors and three sources,
the construction uses $13$ directions and $15$ radial
frequencies per direction, giving $195$ cosine means in total.
All $J$ features are estimated from the same $N$ recordings.

\paperparagraph{Proof organization}
Section~\ref{sec:upper} establishes the inverse stability bounds
of Theorem~\ref{thm:main}.
Section~\ref{sec:confidence} uses these bounds to prove
Theorem~\ref{thm:separation} and the upper bounds in
Theorem~\ref{thm:minimax}.
Section~\ref{sec:lower} constructs moment-matched dictionaries
to establish the matching lower bounds and derives
Corollary~\ref{cor:sample-complexity}.
The upper bounds allow singular noise, whereas the lower-bound
construction uses a fixed positive definite covariance in
$\calS$.
Throughout, constants may depend on the model class,
frequency bank, and target metric. Confidence bounds may also
depend on $\alpha$.
\section{Uniform and separation-dependent inverse stability\stabilitytitlebreak
from finitely many cosine means}\label{sec:upper}

We prove Theorem~\ref{thm:main} by relating discrepancies
in finitely many cosine means to distances between the
underlying dictionaries.

The proof proceeds in three stages.
First, we show that cosine means at suitably chosen radial
frequencies control the moments of the conditional variance
of each measured projection.
We then construct a finite collection of directions that
allows us to recover the shared activation probability
and compare projected dictionary factors.

Second, we use higher-order cumulants to eliminate the
unknown Gaussian noise covariance and recover selected
power sums of the projected factors.
The available powers need not be consecutive because
some Bernoulli cumulants may vanish.

Finally, we establish stability bounds for recovering
the projected factors from these generalized power sums
and lift the resulting matching to the original dictionary.
All discrepancies up to the power-sum recovery stage
are bounded linearly in $\delta_b$.
The H\"older exponent $1/m$ and its improvement under
separation arise in the final matching step.

Fix $\vartheta,\vartheta'\in\Theta$ and use primes for
the second model. The directions selected in the proof
may depend on this pair, while the frequency bank is
fixed independently of both models and the data.
Constants may depend on the model class, grids, radial
scale, and moment orders.

\subsection{From cosine means to variance moments}

For a unit vector $v$, conditional on the activations,
$v^\top Y$ is centered Gaussian with variance $V_v$, where
\begin{equation}\label{eq:variance}
 a_j(v)=v^\top X_jv=(v^\top d_j)^2,\qquad
 V_v=v^\top\Sigma_\epsilon v+\sum_{j=1}^m B_ja_j(v).
\end{equation}
Thus $V_v$ takes at most $K=2^m$ values in $[0,L]$, where
$L=\Lambda+mg_+^2$. Fix $c_{\rm rad}>0$.
At the radial frequencies
$\omega_{v,\ell}=\sqrt{2c_{\rm rad}\ell}\,v$,
$1\leq\ell\leq 2K-1$,
the cosine means are moments of $e^{-c_{\rm rad}V_v}$,
\begin{equation}\label{eq:cos}
 b_{v,\ell}(\vartheta)
 =b_{\omega_{v,\ell}}(\vartheta)
 =\E_\vartheta e^{-c_{\rm rad}\ell V_v}
 =\int z^\ell\,d\lambda_v(z),
\end{equation}
where $\lambda_v$ is the law of $e^{-c_{\rm rad}V_v}$ on
$I=[e^{-c_{\rm rad}L},1]$.

When several conditional variances nearly coincide, locating
the individual support points of $\lambda_v$ can be ill-conditioned.
We can nevertheless control the moments of $V_v$ without
resolving these points. The following interpolation bound
remains uniform as the support points coalesce.

\begin{lemma}[Interpolation on two supports]\label{lem:interp}
Let $\lambda,\lambda'$ be probability measures on a compact interval
$I\subset(0,1]$, each with at most $K$ support points. For every
$f\in C^{2K-1}(I)$,
\[
 \left|\int f\,d(\lambda-\lambda')\right|
 \leq C(f,I,K)\max_{1\leq\ell\leq2K-1}
 \left|\int z^\ell\,d(\lambda-\lambda')(z)\right|.
\]
\end{lemma}

\begin{proof}
The combined supports have $s\leq2K$ distinct points
$z_0,\ldots,z_{s-1}$. On these points $f$ equals its Newton interpolant
\[
 L_f(z)=\sum_{r=0}^{s-1} f[z_0,\ldots,z_r]
 \prod_{j=0}^{r-1}(z-z_j).
\]
The divided differences are bounded by $\sup_I|f^{(r)}|/r!$.
Since $|z_j|\leq1$, each product has coefficient $\ell^1$ norm
at most $2^r$. Thus the coefficients are bounded independently
of the points, and integration against $\lambda-\lambda'$ cancels
the constant term.
\end{proof}

For each fixed integer $q\geq1$, apply Lemma~\ref{lem:interp} with
$f(z)=(-\log z/c_{\rm rad})^q$. For every direction $v$ measured
by the bank in Section~\ref{sec:frame},
\begin{equation}\label{eq:moment}
 \left|\E_\vartheta V_v^q-\E_{\vartheta'}(V'_v)^q\right|
 \leq C_q\delta_b.
\end{equation}

\subsection{Construction and selection of projection directions}
\label{sec:frame}

We require two projection directions for different purposes.
To identify the activation probability, we need a direction
along which every source makes a nonnegligible contribution
to the conditional variance.
To recover the dictionary, we need a direction that preserves
the distances between all candidate pairs of factors from
the two dictionaries, up to a uniform multiplicative constant.

The appropriate directions may depend on the unknown
dictionaries. We therefore construct a fixed finite grid
that contains suitable directions for every pair of
admissible dictionaries.
Polynomial interpolation allows us to measure cosine
means on only a subset of this grid.

We use a grid $\mathcal G$ of $M=2m(m+1)(n-1)+1$ nodes
$t_i=i/(M+1)$, $1\leq i\leq M$. Set
\begin{equation}\label{eq:frame}
 w(t)=(1,t,\ldots,t^{n-1})^\top,\qquad
 H(t)=\|w(t)\|_2^2,\qquad v(t)=w(t)/\sqrt{H(t)}.
\end{equation}
Choose any fixed subset $\mathcal B\subset\mathcal G$ of
$Q=4m(n-1)+1$ nodes. Equation~\eqref{eq:cos} gives $2K-1$
frequencies per node, hence $J=Q(2K-1)$ as in
Equation~\eqref{eq:count}.

Matching requires moments of $V_v$ only through order $2m$.
Write
\[
 D_q(t)=\E_\vartheta V_{v(t)}^q
 -\E_{\vartheta'}(V'_{v(t)})^q.
\]
For each activation pattern,
\[
 H(t)V_{v(t)}
 =w(t)^\top\Bigl(\Sigma_\epsilon+\sum_j B_j X_j\Bigr)w(t)
\]
has degree at most $2(n-1)$ in $t$. Thus $H(t)^qD_q(t)$ has degree
at most $2q(n-1)\leq Q-1$ for $1\leq q\leq2m$.
With $L_i$ the Lagrange basis on $\mathcal B$,
\[
 D_q(t)=\sum_{t_i\in\mathcal B}L_i(t)
          \left(\frac{H(t_i)}{H(t)}\right)^q D_q(t_i).
\]
Since the grids are fixed and $H\geq1$, Equation~\eqref{eq:moment}
gives
\[
 \max_{t\in\mathcal G}|D_q(t)|\leq C\delta_b,
 \qquad 1\leq q\leq2m.
\]
Thus, although cosine means are measured only at the
$Q$ directions in $\mathcal B$, the first $2m$ variance
moments are controlled uniformly over the entire grid
$\mathcal G$.
This distinction allows us to select a matching direction
from the larger grid without increasing the number of
measured features.

Any $n$ distinct rows $v(t)^\top$ from $\mathcal G$ form an
invertible matrix by the Vandermonde determinant.
Let $\sigma_*>0$ be the smallest singular value over these
matrices and set $\beta=\sigma_*/(2\sqrt n)$.
Each unit vector $z$ excludes at most $n-1$ nodes with
$|v(t)^\top z|<\beta$, since $n$ such rows would map $z$
to a vector of norm below $\sqrt n\beta<\sigma_*$.

The $2m$ normalized columns $r_i,r'_j$ exclude at most
$2m(n-1)<Q$ nodes of $\mathcal B$, leaving a measured
direction $v_p$ for recovering $p$.

For matching, apply the same test on $\mathcal G$ to these columns
and to the unit vectors along $d_i\pm d'_j$ whenever $X_i\ne X'_j$.
This excludes at most $(2m+2m^2)(n-1)=M-1$ nodes, leaving a
direction $v_X$ on the full grid. Both directions satisfy
\begin{equation}\label{eq:goodpositive}
 a_i(v),\,a'_j(v)\in[\beta^2g_-^2,g_+^2],
 \qquad v\in\{v_p,v_X\},\quad 1\leq i,j\leq m.
\end{equation}
Write $a_i=a_i(v_X)$, $a'_j=a'_j(v_X)$, and
$u_\pm=d_i\pm d'_j$. Since
$X_i-X'_j=(u_-u_+^\top+u_+u_-^\top)/2$, we obtain for all $i,j$
\begin{equation}\label{eq:alledges}
 \begin{aligned}
 |a_i-a'_j|
=|v_X^\top u_-|\,|v_X^\top u_+|
\geq\beta^2\|u_-\|_2\|u_+\|_2
\geq\beta^2\|X_i-X'_j\|_F.
 \end{aligned}
\end{equation}
For equal factors both sides vanish.

The same direction $v_X$ controls all $m^2$ cross-dictionary
pairs simultaneously. Consequently, any matching obtained
from the projected factors immediately gives a matching
of the original matrix factors with at most a factor
$\beta^{-2}$ increase in error.

The direction $v_p$ belongs to the measured subset
$\mathcal B$, so Equation~\eqref{eq:moment} applies for every
fixed order $q\geq1$, and in particular through order $2K-1$.
The direction $v_X$ may lie outside $\mathcal B$, but
the interpolated moment bounds through order $2m$ suffice
for the subsequent factor matching argument.

\subsection{Stable identification of the shared activation probability}
\label{sec:p}

Along $v_p$, the all-inactive event gives the minimum variance
$v_p^\top\Sigma_\epsilon v_p$. Every activation adds at least
$\beta^2g_-^2$ by Equation~\eqref{eq:goodpositive}.
The mass $(1-p)^m$ at this isolated minimum determines $p$.

The isolation of this minimum depends on the lower gain
bound and the choice of $v_p$, and persists even when
all dictionary atoms coincide.
Moreover, the unknown noise covariance shifts the minimum
without changing its probability mass.
These observations allow us to identify $p$ independently
of the separation between dictionary atoms.

\begin{lemma}[Stability of an isolated minimum]\label{lem:min}
Let $\mu,\mu'$ be probability measures on $[0,L]$, each supported
on at most $K$ points. Their minima $t,t'$ have masses
$w,w'\geq w_0>0$, and each minimum lies at least
$\delta_{\rm iso}>0$ below every other atom of its own measure.
Then
\[
 |t-t'|+|w-w'|
 \leq C\max_{1\leq q\leq2K-1}
 \left|\int x^q\,d(\mu-\mu')(x)\right|,
\]
where $C$ depends only on $L,K,w_0,\delta_{\rm iso}$.
\end{lemma}

\begin{proof}
Write $\eta$ for the maximum moment discrepancy and assume
$t\leq t'$ by symmetry. Remove each measure's minimum and let $U$
be the union of the remaining supports. Every $u\in U$ satisfies
$u\geq t+\delta_{\rm iso}$. Since $|U|\leq2K-2$, the polynomial
\[
 G(x)=\prod_{u\in U}(u-x)
 \quad\text{(with the empty product equal to $1$)}
\]
satisfies $G(t)\geq\min\{1,\delta_{\rm iso}\}^{2K-2}>0$.
Both $G(x)$ and $(x-t')G(x)$ have degree at most $2K-1$.
Their coefficients are uniformly bounded since their roots lie in
$[0,L]$ and their leading coefficients have absolute value one.
The constant terms cancel against $\mu-\mu'$, so both integrals
below are $O(\eta)$. Only the minima contribute, giving
\begin{align*}
 \int (x-t')G(x)\,d(\mu-\mu')(x)
 &=w(t-t')G(t),\\
 \int G\,d(\mu-\mu')
 &=(w-w')G(t)+w'[G(t)-G(t')].
\end{align*}
Since $w\geq w_0$, the first identity gives $|t-t'|\leq C\eta$.
The second gives $|w-w'|\leq C\eta$ since $G'$ is uniformly bounded
on $[0,L]$.
\end{proof}

Because $v_p$ is measured, Equation~\eqref{eq:moment} holds in
particular through order $2K-1$. Apply Lemma~\ref{lem:min} to the
laws of $V_{v_p}$ and $V'_{v_p}$ with $\delta_{\rm iso}=\beta^2g_-^2$
and $w_0=(1-\max\mathcal P)^m>0$.
The map $w\mapsto1-w^{1/m}$ is Lipschitz on $[w_0,1]$, so
\begin{equation}\label{eq:p}
 |(1-p)^m-(1-p')^m|\leq C\delta_b,
 \qquad |p-p'|\leq C_p\delta_b.
\end{equation}

\subsection{Recovery of factor power sums from cumulants}

Having established stability of the activation probability,
we next recover information about the projected factors.
The first moment of the conditional variance satisfies
\[
 \E_\vartheta V_v
 =v^\top\Sigma_\epsilon v+p\sum_{i=1}^m a_i(v).
\]
Since $\Sigma_\epsilon$ is unknown, this moment alone does
not separate the contributions of the dictionary and the
noise. Higher-order cumulants eliminate the unknown additive
term and allow us to recover power sums of the projected
factors.

For $v=v_X$, conditioning on the activations yields
\[
 \log\E_\vartheta e^{t v^\top Y}
 =\log\E_\vartheta e^{t^2 V_v/2}
 =\tfrac12 t^2v^\top\Sigma_\epsilon v+
   \sum_{i=1}^m\log(1-p+p e^{t^2a_i/2}).
\]
Comparing Taylor coefficients in $t$ gives
\[
 \mathrm{cum}_{2k}(v^\top Y)
 =(2k-1)!!\,\mathrm{cum}_k(V_v).
\]
By Section~\ref{sec:frame}, the first $2m$ moments of $V_v$ are
uniformly bounded and differ by $O(\delta_b)$ between models.
Since $\mathrm{cum}_k(V_v)$ is a polynomial in the first $k$ moments,
we obtain
\[
 \left|\mathrm{cum}_{2k}(v^\top Y)
 -\mathrm{cum}_{2k}(v^\top Y')\right|
 \leq C\delta_b,\qquad 1\leq k\leq2m.
\]

The Gaussian noise contributes only to the quadratic term. With
$\kappa_k(p)$ the $k$th Bernoulli cumulant, we obtain
\begin{equation}\label{eq:cum}
 \mathrm{cum}_{2k}(v^\top Y)=A_k(p)S_k,\qquad
 A_k(p)=(2k-1)!!\,\kappa_k(p),\qquad
 S_k=\sum_{i=1}^m a_i^k,\quad k\geq2.
\end{equation}

Recovering $S_k$ from Equation~\eqref{eq:cum} requires
$A_k(p)$ to be nonzero.
For example, when $p=1/2$, all odd Bernoulli cumulants
of order at least three vanish. In the three-source
example, the sixth cumulant of the projected observation
therefore provides no information about $S_3$.
Nevertheless, the fourth, eighth, and twelfth cumulants
provide access to $S_2$, $S_4$, and $S_6$, respectively.

More generally, the coefficients $A_k(p)$ can vanish, but
consecutive ones never vanish together in $(0,1)$.
Indeed, for $\psi_p(u)=\log(1-p+pe^u)$ and
$p_u=pe^u/(1-p+pe^u)$, the identity
$\psi_p(u+h)-\psi_p(u)=\psi_{p_u}(h)$ gives
$\psi_p^{(k)}(u)=\kappa_k(p_u)$.
Differentiating at $u=0$ yields
\[
 \kappa_{k+1}(p)=p(1-p)\kappa'_k(p).
\]
Starting with $\kappa_2(p)=p(1-p)$, induction shows that each
$\kappa_k$ for $k\geq2$ has degree $k$ and $k$ simple roots in $[0,1]$.
Rolle's theorem places all $k-1$ derivative roots strictly between
successive roots, and the recurrence restores the endpoints.

Since $A_2(p)=3p(1-p)>0$, choose
\[
 k_1=2,\qquad
 k_j\in\operatorname*{arg\,max}_{k\in\{2j-1,2j\}}|A_k(p)|,
 \qquad 2\leq j\leq m.
\]
Then $k_1<\cdots<k_m\leq2m$, and compactness of $\mathcal P$ gives
$|A_{k_j}(p)|\geq a_*>0$ uniformly in $p$ and $j$.

Although the selected orders depend on the unknown activation
probability, the selection is used only in the stability proof.
Neither the frequency bank nor the statistical procedures
require prior knowledge of $p$ or an explicit selection of
cumulant orders.

For each selected $k$, write $S'_k=\sum_i(a'_i)^k$.
We need only the lower bound on $|A_k(p)|$, since
Equation~\eqref{eq:cum} gives
\begin{equation}\label{eq:one-sided}
 \begin{aligned}
 A_k(p)(S_k-S'_k)
=\mathrm{cum}_{2k}(v^\top Y)
 -\mathrm{cum}_{2k}(v^\top Y')
\quad+[A_k(p')-A_k(p)]S'_k.
 \end{aligned}
\end{equation}
The last term is $O(\delta_b)$ by Equation~\eqref{eq:p}, since
$A_k$ is Lipschitz on $[0,1]$ and $S'_k\leq m g_+^{2k}$.
Dividing by $A_k(p)$ therefore gives
\[
 \max_{1\leq j\leq m}|S_{k_j}-S'_{k_j}|
 \leq C\delta_b.
\]

\subsection{Generalized power sums and factor matching}
\label{sec:powers}

We have reduced dictionary recovery to comparing two
multisets of positive scalars through their power sums
at $m$ selected orders. These orders need not be
consecutive, so Newton's identities do not apply directly.

A further difficulty is that changes in different entries
may cancel in the power sums.
To control the largest matching error, we construct a
polynomial whose sign agrees with the difference between
the two counting functions. Integrating against this
polynomial prevents cancellation and yields a quantitative
inverse bound.

\begin{lemma}[Inversion of positive power sums]\label{lem:power}
Fix $0<a\leq b<\infty$ and positive integers $k_1<\cdots<k_m$.
For $x,y\in[a,b]^m$, write
\[
 \varepsilon(x,y)
 =\max_{1\leq j\leq m}
 \left|\sum_i x_i^{k_j}-\sum_i y_i^{k_j}\right|.
\]
The nondecreasing rearrangements satisfy
\begin{equation}\label{eq:power}
 d:=\max_i|x_{(i)}-y_{(i)}|
 \leq C\varepsilon(x,y)^{1/m},
\end{equation}
where $C$ depends only on the interval and the exponents.
\end{lemma}

\begin{proof}
\emph{Step 1. Locate the gap.}
Assume $d>0$ and set
\[
 F(t)=\sum_i\mathbf 1_{\{x_i\leq t\}}
 -\sum_i\mathbf 1_{\{y_i\leq t\}}.
\]
This integer-valued function vanishes outside $[a,b]$ and has
total variation at most $2m$. Ignoring zeros, $\ell$ sign changes
require at least $2\ell+2$ units of variation, including departure
from and return to zero. Hence $\ell\leq m-1$.

Choose $i$ attaining $d$. On the open interval $I_d$ between
$x_{(i)}$ and $y_{(i)}$, we have $F\geq1$ if $x_{(i)}<y_{(i)}$,
since at least $i$ entries of $x$ and at most $i-1$ of $y$ are
counted. Otherwise $F\leq-1$ there.

\emph{Step 2. Match the signs.}
We seek a polynomial in the span of
$t^{k_1-1},\ldots,t^{k_{\ell+1}-1}$ that changes sign
between successive blocks of opposite sign of $F$.
Restricting the polynomial to this span ensures that
its integral against $F$ can be expressed using only
the available power sums.
The generalized Vandermonde determinant provides such
a polynomial.

Choose $s_1<\cdots<s_\ell$ in $[a,b]$ between successive blocks
of opposite sign. All lie outside $I_d$ since $F$ has constant
sign there. Set $s_{\ell+1}=t$ and $e_j=k_j-1$.
The generalized Vandermonde factorization \cite{chan2004} gives
\begin{equation}\label{eq:alt}
 q(t)=\frac{\det(s_i^{e_j})_{i,j=1}^{\ell+1}}
              {\prod_{1\leq i<j\leq\ell}(s_j-s_i)}
 =\prod_{i=1}^\ell(t-s_i)\,
 S_\lambda(s_1,\ldots,s_\ell,t),
\end{equation}
where $\lambda=(e_{\ell+1}-\ell,\ldots,e_2-1,e_1)$.
For $\ell=0$, $q(t)=t^{e_1}$.
The nonzero Schur polynomial $S_\lambda$ has nonnegative
coefficients, hence a positive minimum on $[a,b]^{\ell+1}$.
Its positivity ensures that all sign changes of $q$ on
$[a,b]$ are determined by the prescribed linear factors.
Choose the sign of $q$ so that $Fq\geq0$ almost everywhere.

\emph{Step 3. Bound the integral.}
Expanding the last row gives
\[
 q(t)=\sum_{j=1}^{\ell+1}c_j k_j t^{k_j-1}.
\]
The factored form in Equation~\eqref{eq:alt} is polynomial
in the nodes, so the $c_j$ stay bounded even as nodes
coalesce. Integrating the indicators over $[a,b]$ gives
\[
 \int_\R F(t)q(t)\,dt
 =\sum_{j=1}^{\ell+1}c_j\sum_i(y_i^{k_j}-x_i^{k_j})
 \leq C\varepsilon(x,y).
\]
On the middle third of $I_d$, $|t-s_i|\geq d/3$ for $i\leq\ell$.
Thus the integral is at least $c(d/3)^{\ell+1}\geq c'd^m$, since
$\ell+1\leq m$ and $d\leq b-a$.
Combining the two bounds gives Equation~\eqref{eq:power}.
\end{proof}

Equation~\eqref{eq:alledges} controls projected distances
between factors from different dictionaries.
It does not directly guarantee that projection preserves
the separation between factors of the same dictionary.

Nevertheless, when the matching error is sufficiently
small relative to $\Delta_X(D)$, the cross-dictionary
bounds imply that the matched intervals are well
separated. This observation allows us to strengthen
the integral lower bound in Lemma~\ref{lem:power} using
only the separation of the true dictionary.

\begin{lemma}[One-sided stability of separated factor matching]
\label{lem:sep-match}
Let $X_i,X'_j$ be the rank-one factors of dictionaries $D,D'$ with
gains in $[g_-,g_+]$. Suppose $a_1,\ldots,a_m$ and
$a'_1,\ldots,a'_m$ lie in a fixed compact subinterval of
$(0,\infty)$ and satisfy
\[
 |a_i-a'_j|\geq\kappa\|X_i-X'_j\|_F
 \qquad\text{for all }i,j,
\]
with $\kappa>0$. For fixed positive integers $k_1<\cdots<k_m$,
let $\varepsilon=\varepsilon(a,a')$ denote the power-sum
discrepancy of the two lists $a=(a_i)_{i=1}^m$ and
$a'=(a'_i)_{i=1}^m$ at these orders, as in Lemma~\ref{lem:power}.
If $\Delta_D:=\Delta_X(D)>0$, then
\begin{equation}\label{eq:sep-scalar}
 \max_i|a_{(i)}-a'_{(i)}|
 \leq C\min\{\varepsilon^{1/m},\,
 \Delta_D^{-(m-1)}\varepsilon\},
\end{equation}
where $C$ depends only on the interval, the exponents, $\kappa$,
and the gain bounds.
\end{lemma}

\begin{proof}
Sort each list in nondecreasing order, permuting its factors
accordingly. For $d=\max_i|a_i-a'_i|$, Lemma~\ref{lem:power}
gives $d^m\leq C\varepsilon$. If $d=0$ we are done.
If $d\geq\kappa\Delta_D/8$, divide by $d^{m-1}$ to obtain
\[
 d\leq\frac{C\varepsilon}{d^{m-1}}
 \leq C\left(\frac{8}{\kappa}\right)^{m-1}
 \frac{\varepsilon}{\Delta_D^{m-1}},
\]
which gives the second bound in Equation~\eqref{eq:sep-scalar}.

Suppose $0<d<\kappa\Delta_D/8$.
Since $\|X_j-X'_j\|_F\leq d/\kappa$, for $i\ne j$,
\[
 \begin{aligned}
 |a_i-a_j|
 &\geq |a_i-a'_j|-d\geq\kappa\|X_i-X'_j\|_F-d\\
 &\geq\kappa\bigl(\|X_i-X_j\|_F
       -\|X_j-X'_j\|_F\bigr)-d\geq\kappa\Delta_D-2d.
 \end{aligned}
\]
The intervals joining $a_i$ to $a'_i$ are therefore at least
$\kappa\Delta_D-4d\geq\kappa\Delta_D/2$ apart.
Discard zero-length intervals.
Then $F$ from Lemma~\ref{lem:power} is $\pm1$ inside
each remaining interval and zero in the gaps.

Place a node midway across each gap between consecutive remaining
intervals of opposite sign. Every node is at least
$\kappa\Delta_D/4$ from every remaining interval.
On the longest one, Equation~\eqref{eq:alt} gives
$|q|\geq c\Delta_D^\ell$.
Step~3 of Lemma~\ref{lem:power} with $Fq\geq0$ yields
\[
 c'd\Delta_D^{m-1}
 \leq c d\Delta_D^\ell
 \leq\int_\R F(t)q(t)\,dt
 \leq C\varepsilon,
\]
since $\ell\leq m-1$ and $\Delta_D\leq2g_+^2$.
This proves Equation~\eqref{eq:sep-scalar}.
\end{proof}

The improvement comes from the distance between the nodes $s_i$
and the longest matching interval. In Lemma~\ref{lem:power},
each node lies at least $d/3$ from the middle third of this
interval, giving an integral of at least $cd^m$.
In Lemma~\ref{lem:sep-match}, when $d<\kappa\Delta_D/8$,
we can place every node at least $\kappa\Delta_D/4$ from
the entire interval. Since there are at most $m-1$ such nodes,
the integral is at least $c'd\Delta_D^{m-1}$.
This accounts for the separation exponent $m-1$ in
Theorem~\ref{thm:main}(ii).

\paperparagraph{Lifting the matching to all four targets}
Let $\pi$ pair the two lists along $v_X$ in nondecreasing order.
We have $\varepsilon\leq C\delta_b$ for the selected exponents.
Since only finitely many exponent lists can occur, the constants
are uniform. Equation~\eqref{eq:alledges} and Lemma~\ref{lem:power} give
\begin{equation}\label{eq:lift}
 \rho_X(\calX,\calX')
 \leq\max_i\|X_i-X'_{\pi(i)}\|_F
 \leq\beta^{-2}\max_i|a_i-a'_{\pi(i)}|
 \leq C\delta_b^{1/m}.
\end{equation}
For $\Delta_X(D)>0$, Lemma~\ref{lem:sep-match} with $\kappa=\beta^2$
also gives
\[
 \max_i\|X_i-X'_{\pi(i)}\|_F
 \leq C\frac{\delta_b}{\Delta_X(D)^{m-1}}
\]
for the same matching.

For rank-one factors, $\tr X=\|X\|_F\geq g_-^2$.
Adding and subtracting $X'/\tr X$ and using the reverse
triangle inequality gives
\begin{equation}\label{eq:norm}
 \left\|\frac{X}{\tr X}-\frac{X'}{\tr X'}\right\|_F
 \leq \frac{2}{g_-^2}\|X-X'\|_F.
\end{equation}
The chordal distance is $1/\sqrt2$ times this normalized distance.
For either set target, the largest matched distance bounds the
Hausdorff distance. Together with Equation~\eqref{eq:p},
this completes the proof of Theorem~\ref{thm:main}.

\section{Statistical calibration by inversion}\label{sec:confidence}

We prove Theorem~\ref{thm:separation} and the upper bounds in
Theorem~\ref{thm:minimax}. The same comparison underlies both
procedures. We bound the distance from the true target to each
target retained by the confidence band and to the target selected
by minimum distance. In both cases, only the separation of the
true dictionary enters the bound.

\subsection{From empirical cosine means to calibration error}

Fix $\vartheta=(D,p,\Sigma_\epsilon)\in\Theta$ and write
$e_N=\|\widehat b-b(\vartheta)\|_\infty$.
For each frequency, the empirical cosine mean averages $N$
independent random variables in $[-1,1]$.
Hoeffding's inequality and a union bound over the $J$ frequencies
give
\begin{equation}\label{eq:hoeff}
 \sup_{\vartheta\in\Theta}P_\vartheta^{\otimes N}\{e_N>h\}
 \leq 2J e^{-Nh^2/2},\qquad h>0.
\end{equation}
This argument allows us to use the same recordings at all
frequencies because the union bound requires no independence
across frequencies.
Integrating the tail bound with $u=\sqrt N h$ yields
\begin{equation}\label{eq:mean-feature-error}
 \sup_{\vartheta\in\Theta}\E_\vartheta e_N
 \leq \frac{1}{\sqrt N}\int_0^\infty
       \min\{1,2J e^{-u^2/2}\}\,du
 = C_J N^{-1/2}.
\end{equation}
Here $C_J>1$ because the integrand equals $1$ on
$[0,\sqrt{2\log(2J)}]$ and $J\geq1$.

To apply Theorem~\ref{thm:main} in both recovery regimes, write
\[
 \phi_\Delta(u)=
 \begin{cases}
 u^{1/m}, & \Delta=0,\\
 \min\{u^{1/m},\,u/\Delta^{m-1}\}, & \Delta>0,
 \end{cases}
 \qquad u\geq0.
\]
The rate in Equation~\eqref{eq:sep-rate-function} is precisely
$r_N(\Delta)=\phi_\Delta(N^{-1/2})$.
For any candidate $\widetilde\vartheta\in\Theta$, the triangle
inequality gives
\[
 \|b(\widetilde\vartheta)-b(\vartheta)\|_\infty
 \leq \|b(\widetilde\vartheta)-\widehat b\|_\infty+e_N.
\]
Let $C_{\rm inv}$ be the larger of the two constants bounding
the target distance in Equations~\eqref{eq:inverse}
and~\eqref{eq:sep-inverse}. Applying Theorem~\ref{thm:main}
with $\vartheta$ as the first argument yields
\begin{equation}\label{eq:candidate-comparison}
 \rho_T\bigl(T(\widetilde\vartheta),T(\vartheta)\bigr)
 \leq C_{\rm inv}\phi_{\Delta_X(D)}
 \bigl(\|b(\widetilde\vartheta)-\widehat b\|_\infty+e_N\bigr).
\end{equation}
This inequality holds for every sample and every candidate,
including candidates with repeated atoms.

For any nonnegative random variable $U$ with
$\E_\vartheta U\leq A N^{-1/2}$ and $A\geq1$, we have
\begin{equation}\label{eq:mean-modulus}
 \E_\vartheta\phi_\Delta(U)
 \leq \phi_\Delta(\E_\vartheta U)
 \leq A r_N(\Delta).
\end{equation}
Indeed, $\phi_\Delta$ is nondecreasing and concave, since
for $\Delta>0$ it is the pointwise minimum of two nondecreasing
concave functions. Jensen's inequality gives the first bound.
The second follows from monotonicity and
$\phi_\Delta(Au)\leq A\phi_\Delta(u)$ for $A\geq1$, which
holds by concavity and $\phi_\Delta(0)=0$.

\subsection{Inverting a confidence band}

\paperparagraph{Measurability}
Replace $\widehat b$ in Equation~\eqref{eq:radius} by
$z\in Z=[-1,1]^J$ and write $\calC(z)$ for the resulting
target region. By continuity of $b$, the pairs
$(z,\vartheta)\in Z\times\Theta$ satisfying
$\|b(\vartheta)-z\|_\infty\leq h_N$ form a compact set.
Its image under the continuous map
$(z,\vartheta)\mapsto(z,T(\vartheta))$ is the compact graph
$\Gamma=\{(z,t):t\in\calC(z)\}$.
For each fixed $t\in T(\Theta)$, the set
$\{z:t\in\calC(z)\}$ is therefore closed.

Each nonempty $\calC(z)$ is compact and attains its diameter.
For $r>0$, the set $\{z:\diam_{\rho_T}(\calC(z))\geq r\}$
is the projection onto $Z$ of the compact set
\[
 \bigl\{(z,t,t'):(z,t),(z,t')\in\Gamma,\ \rho_T(t,t')\geq r\bigr\}.
\]
This projection is closed. For $r\leq0$ the diameter event
is all of $Z$, since the empty region has diameter zero.
Substituting $z=\widehat b$ proves measurability of the membership
events and the diameter required in Section~\ref{sec:model}.

At $h=h_N$ from Equation~\eqref{eq:radius}, the right-hand side of
Equation~\eqref{eq:hoeff} equals $\alpha$.
On $\{e_N\leq h_N\}$, the true parameter belongs to
$\widehat\Theta_N$, so $T(\vartheta)\in\calC_N$.
This proves Equation~\eqref{eq:uniform-coverage} for every $N\geq1$.
The same event gives simultaneous coverage of all four targets.

For every sample, any two parameters in $\widehat\Theta_N$ have
feature vectors at most $2h_N$ apart in the sup norm.
Equation~\eqref{eq:inverse} therefore gives
\[
 \diam_{\rho_T}(\calC_N)
 \leq\min\{M_T,\,C_T(2h_N)^{1/m}\},
\]
including when $\calC_N$ is empty. This proves
Equation~\eqref{eq:diam}.

Even when $D$ is separated, two dictionaries retained by the
band may both contain repeated atoms. To exploit the separation
of $D$, we compare each retained dictionary with $D$.
For every $\widetilde\vartheta\in\widehat\Theta_N$,
Equation~\eqref{eq:candidate-comparison} gives
\[
 \rho_T\bigl(T(\widetilde\vartheta),T(\vartheta)\bigr)
 \leq C_{\rm inv}\phi_{\Delta_X(D)}(h_N+e_N).
\]
The triangle inequality through $T(\vartheta)$ then yields
\[
 \diam_{\rho_T}(\calC_N)
 \leq 2C_{\rm inv}\phi_{\Delta_X(D)}(h_N+e_N).
\]
This bound holds trivially for the empty region. It also holds
when $\vartheta\notin\widehat\Theta_N$, so we can take expectations
over the full sampling distribution.

Write $h_N=H_\alpha N^{-1/2}$ with
$H_\alpha=\sqrt{2\log(2J/\alpha)}$.
By Equation~\eqref{eq:mean-feature-error},
$\E_\vartheta(h_N+e_N)\leq(H_\alpha+C_J)N^{-1/2}$.
Applying Equation~\eqref{eq:mean-modulus} gives
\[
 \E_\vartheta\diam_{\rho_T}(\calC_N)
 \leq C_\alpha r_N\bigl(\Delta_X(D)\bigr),
 \qquad C_\alpha=2C_{\rm inv}(H_\alpha+C_J).
\]
This proves Equation~\eqref{eq:sep-adapt-conf}, including the
case $\Delta_X(D)=0$.

\subsection{Point estimation by minimum distance}\label{sec:pointupper}

Recall the estimator in Equation~\eqref{eq:min-distance-estimator}.
The finite list and the rule for breaking ties make
$\widehat T_N$ Borel measurable. Indeed, each index is selected
on a Borel set defined by finitely many strict and weak
inequalities between continuous functions of $\widehat b$.

The net in $b(\Theta)$ contains a point within $N^{-1/2}$ of
$b(\vartheta)$ in the sup norm. Its distance to $\widehat b$
is at most $e_N+N^{-1/2}$. By minimality,
\[
 \|b(\widehat\vartheta_N)-\widehat b\|_\infty
 \leq e_N+N^{-1/2}.
\]
Thus the discretization contributes at most the sampling
scale to the feature error.
Equation~\eqref{eq:candidate-comparison} yields
\[
 \rho_T\bigl(\widehat T_N,T(\vartheta)\bigr)
 \leq C_{\rm inv}\phi_{\Delta_X(D)}(2e_N+N^{-1/2}).
\]
Since $\E_\vartheta(2e_N+N^{-1/2})\leq(2C_J+1)N^{-1/2}$,
Equation~\eqref{eq:mean-modulus} gives
\[
 \E_\vartheta\rho_T\bigl(\widehat T_N,T(\vartheta)\bigr)
 \leq C r_N\bigl(\Delta_X(D)\bigr),
 \qquad C=C_{\rm inv}(2C_J+1).
\]
This proves Equation~\eqref{eq:sep-adapt-est} and completes
the proof of Theorem~\ref{thm:separation}.

The same rate holds for any measurable fit
$\widetilde\vartheta_N\in\Theta$ satisfying
\[
 \|b(\widetilde\vartheta_N)-\widehat b\|_\infty
 \leq \inf_{\xi\in\Theta}\|b(\xi)-\widehat b\|_\infty
       + A_{\rm opt} N^{-1/2}
\]
for a fixed $A_{\rm opt}\geq0$. The global infimum is at most
$e_N$ because $\vartheta\in\Theta$. Applying
Equations~\eqref{eq:candidate-comparison} and~\eqref{eq:mean-modulus}
with $U=2e_N+A_{\rm opt}N^{-1/2}$ gives
\[
 \E_\vartheta\rho_T\bigl(T(\widetilde\vartheta_N),T(\vartheta)\bigr)
 \leq C_{\rm inv}(2C_J+A_{\rm opt})\,r_N\bigl(\Delta_X(D)\bigr).
\]

On each nonempty $\Theta_\Delta$, monotonicity gives
$r_N(\Delta_X(D))\leq r_N(\Delta)$.
Moreover, honesty over $\Theta$ implies honesty on $\Theta_\Delta$.
Taking suprema in Equations~\eqref{eq:sep-adapt-est}
and~\eqref{eq:sep-adapt-conf} over $\Theta_\Delta$
and using the definitions of the minimax risks gives
\[
 R^{\rm est}_{N,T}(\Theta_\Delta)\leq C r_N(\Delta),
 \qquad
 \mathfrak R_{N,T}(\alpha;\Theta_\Delta)
 \leq C_\alpha r_N(\Delta).
\]
These upper bounds in Theorem~\ref{thm:minimax} hold for every
$N\geq1$ and every $\Delta\geq0$ with $\Theta_\Delta$ nonempty,
including under singular noise covariance.
Setting $\Delta=0$ gives the unrestricted upper bounds
in Equation~\eqref{eq:rate}.

The same procedures attain these upper bounds on all such
classes without knowing $\Delta$. Section~\ref{sec:lower}
establishes matching lower bounds for sufficiently small
$\Delta$ and sufficiently large $N$ when $\calS$ contains a
positive definite matrix, even for procedures that know
$\Delta$ and use the full sample.

\section{Sharp minimax lower bounds}\label{sec:lower}

We prove the lower bounds in Theorem~\ref{thm:minimax} for
procedures that may use all $N$ recordings and know $\Delta$.
We construct a pair of dictionaries using an angular scale $s$
and a perturbation $\eta$. The factor separation within each
dictionary is of order $s$. For each of the four targets, the
distance between the two models is of order $s|\eta|$.

Matching the first $m-1$ angular power sums bounds the Pearson
divergence for one recording by $C\eta^2s^{2m}$.
Thus the two models remain difficult to distinguish from
$N$ recordings when $\sqrt N\,|\eta|s^m$ is small.
Choosing $s$ and $\eta$ subject to this constraint and the
separation threshold $\Delta$ gives both recovery regimes.

\subsection{Moment-matched angular dictionaries}

Fix $p_0\in\mathcal P$, a common gain $g_0\in[g_-,g_+]$, and
a positive definite $\Sigma_{\epsilon,0}\in\calS$.
We use these same values in both models, so the lower bounds
hold even if all three are known.

Choose $h=(h_1,\ldots,h_m)$ with $-1=h_1<\cdots<h_m=1$ and let
$q(z)=\prod_{j=1}^m(z-h_j)$. For small $|\eta|$, the simple roots
of $q$ extend by the implicit function theorem to real analytic
roots $h_j(\eta)$ of $q+\eta$, with $h_j(0)=h_j$.
Since $h_j'(\eta)=-1/q'(h_j(\eta))$, the mean value theorem gives
$|h_j(\eta)-h_j|\asymp|\eta|$ uniformly in $j$.
Only the constant term changes, so Newton's identities give
\begin{equation}\label{eq:match}
 \sum_{j=1}^m \bigl(h_j(\eta)^k-h_j^k\bigr)
 =\begin{cases}
 0, & 1\leq k<m,\\
 -m\eta, & k=m.
 \end{cases}
\end{equation}

With $u=e_1$ and $v=e_2$, take the columns of $D_{s,\eta}$ to be
$g_0r_j(s,\eta)$, where
\begin{equation}\label{eq:path}
 r_j(s,\eta)=r(sh_j(\eta)),\qquad r(z)=u\cos z+v\sin z.
\end{equation}
Write $\vartheta_{s,\eta}=(D_{s,\eta},p_0,\Sigma_{\epsilon,0})\in\Theta$,
with law $P_{s,\eta}$ and target $T_{s,\eta}$. All columns coincide
at $s=0$. There exist $s_0,\eta_0>0$ such that, for every target
$T$ in Table~\ref{tab:targets},
\begin{align}
 \Delta_X(D_{s,\eta})&\asymp s,
 &0<s\leq s_0,\quad |\eta|&\leq\eta_0,\label{eq:sep-path-gap}\\
 d_T:=\rho_T(T_{s,0},T_{s,\eta})&\asymp s|\eta|,
 &0<s\leq s_0,\quad 0<|\eta|&\leq\eta_0.\label{eq:lowersep}
\end{align}
The bounds are uniform over the indicated ranges. The thresholds
and implicit constants may depend on $h,p_0,g_0,\Sigma_{\epsilon,0}$.

To see this, choose $\eta_0$ so distinct roots stay uniformly separated
and $|h_j-h_k(\eta)|>\max_i|h_i(\eta)-h_i|$ for $j\ne k$.
Choose $s_0$ so all angles lie in $(-\pi/4,\pi/4)$ for
$|s|\leq s_0$ and $|\eta|\leq\eta_0$. For an angular gap
$\phi\in[0,\pi/2)$, the ray and factor distances are $\sin\phi\asymp\phi$
and $\sqrt{2}g_0^2\sin\phi$. Both increase strictly with $\phi$.
Thus for $s>0$ the identity pairing matches mutual nearest neighbors
and uniquely minimizes the maximum gap, attaining both the
Hausdorff and bottleneck distances.

\subsection{High-order cancellation in the observation laws}\label{sec:density}

In the separated regime, $|\eta|$ can shrink with $N$ at fixed $s$.
A bound of order $s^{2m}$ alone would then fail to capture the
decrease in divergence. We prove
$\chi^2(P_{s,0},P_{s,\eta})\leq C\eta^2s^{2m}$ uniformly for
$|s|\leq s_0$ and $|\eta|\leq\eta_0$.

By Equation~\eqref{eq:suppcf}, the characteristic function
$\varphi_{s,\eta}(t)=b_t(\vartheta_{s,\eta})$ is positive.
Taking logarithms gives
\begin{align}
 \log\varphi_{s,\eta}(t)
 &=-\tfrac12 t^\top\Sigma_{\epsilon,0}t+\sum_{j=1}^m F_t(sh_j(\eta)),
 \nonumber\\
 F_t(z)&=\log\bigl(1-p_0+p_0 e^{-g_0^2(t^\top r(z))^2/2}\bigr).
 \label{eq:logcf}
\end{align}
The value at $s=0$ is independent of $\eta$. For $1\leq k\leq m$,
\[
 \left.\partial_s^k\log\varphi_{s,\eta}(t)\right|_{s=0}
 =F_t^{(k)}(0)\sum_{j=1}^m h_j(\eta)^k.
\]
By Equation~\eqref{eq:match}, these derivatives agree with those
at $\eta=0$ through order $m-1$, and the $m$th derivative changes
by $-m\eta F_t^{(m)}(0)$. Exponentiation preserves the agreement
through order $m-1$.

We now transfer the cancellation to the densities.
Given the active subset $A$, the observation is centered Gaussian
with covariance
\[
 C_A(s,\eta)=\Sigma_{\epsilon,0}+g_0^2
 \sum_{j\in A}r_j(s,\eta)r_j(s,\eta)^\top.
\]
Positive definite noise gives $C_A\succeq\Sigma_{\epsilon,0}\succ0$
for every $A$, including the empty subset. Since $C_A$ is smooth
on the compact parameter rectangle, the $s$-derivatives of
$e^{-t^\top C_A t/2}$ through order $m$ are bounded uniformly by
$C(1+\|t\|_2^{2m})e^{-c\|t\|_2^2}$. This integrable bound applies
to the finite mixture as well. Differentiating under Fourier
inversion shows that the densities agree through order $m-1$
in $s$ at zero.

To control the denominator in the Pearson integral, whiten both
laws by $W^{-1/2}$, where $W=\Sigma_{\epsilon,0}+mg_0^2uu^\top$
is the all-active covariance at $s=0$. Then
$M_A=W^{-1/2}C_AW^{-1/2}$ satisfies $M_A(0,\eta)\preceq I$ with
equality for the all-active subset. By continuity and compactness,
decreasing $s_0$ if necessary gives
\[
 c_1 I\preceq M_A(s,\eta)\preceq\tfrac54 I,\qquad
 M_{\rm all}(s,\eta)\succeq\tfrac34 I,\qquad c_1>0.
\]
The all-active component has weight $p_0^m$. The two bounds on
its covariance give a lower bound on the whitened mixture density
$f_{s,\eta}(z)\geq c e^{-2\|z\|_2^2/3}$.

Each Gaussian log density is quadratic in $z$, with coefficients
smooth on $|s|\leq s_0$ and $|\eta|\leq\eta_0$. Hence each $s$ or
$\eta$ derivative adds at most two degrees to the polynomial
multiplying the density. Using $M_A\preceq\tfrac54 I$ gives
\begin{equation}\label{eq:envelope}
 |\partial_s^m f_{s,\eta}(z)|+
 |\partial_\eta\partial_s^m f_{s,\eta}(z)|
 \leq C G(z),\qquad
 G(z)=(1+\|z\|_2^{2m+2})e^{-2\|z\|_2^2/5}.
\end{equation}
The mixed derivative controls the effect of a small perturbation.
By the mean value theorem in $\eta$ and Equation~\eqref{eq:envelope},
\[
 \bigl|\partial_s^m f_{s,\eta}(z)-\partial_s^m f_{s,0}(z)\bigr|
 \leq C|\eta|G(z).
\]
Since $W$ is fixed, the whitened densities still agree through
order $m-1$ in $s$ at zero. Taylor's theorem applied to their
difference now gives
\[
 |f_{s,0}(z)-f_{s,\eta}(z)|\leq C|\eta||s|^m G(z).
\]
Pearson divergence is invariant under this change of coordinates, so
\begin{align}
 \chi^2(P_{s,0},P_{s,\eta})
 &=\int_{\R^n}\frac{(f_{s,0}(z)-f_{s,\eta}(z))^2}{f_{s,\eta}(z)}\,dz
 \nonumber\\
 &\leq C\eta^2s^{2m}\int_{\R^n}G(z)^2e^{2\|z\|_2^2/3}\,dz
 \leq C'\eta^2s^{2m}.\label{eq:chi}
\end{align}
The integral is finite since $-4/5+2/3=-2/15<0$.
The same lower bound on $f_{s,0}$ gives Equation~\eqref{eq:chi}
with the laws interchanged.

\subsection{Full-sample minimax lower bounds}\label{sec:diam-lower}

Consider any two models in $\Theta_\Delta$ with targets $t,t'$
at distance $d=\rho_T(t,t')$. Let $P,P'$ denote their respective
laws for one recording.
Write $Q=P^{\otimes N}$ and $Q'=(P')^{\otimes N}$.
We use the convention $\TV(P,P')=\sup_E|P(E)-P'(E)|$.
Pinsker's inequality, additivity of Kullback--Leibler divergence,
and $\KL(P\Vert P')\leq\chi^2(P,P')$ give
\begin{equation}\label{eq:producttv}
 \TV(Q,Q')\leq\sqrt{N\KL(P\Vert P')/2}
 \leq\sqrt{N\chi^2(P,P')/2}.
\end{equation}
We take both divergences to be infinite if $P\not\ll P'$.

For any estimator, the triangle inequality gives a pointwise
lower bound of $d$ on the sum of the two losses.
Let $w,w'$ be the densities of $Q,Q'$ with respect to $\mu=Q+Q'$.
Integrating against the smaller density gives
\[
 \begin{aligned}
 \E_Q\rho_T(\widehat T_N,t)+\E_{Q'}\rho_T(\widehat T_N,t')
 &\geq d\int\min\{w,w'\}\,d\mu\\
 &=d\bigl(1-\TV(Q,Q')\bigr).
 \end{aligned}
\]
The larger risk is at least half this sum, so
\[
 R^{\rm est}_{N,T}(\Theta_\Delta)
 \geq \tfrac{d}{2}\bigl(1-\TV(Q,Q')\bigr).
\]

Now let $\calC_N$ be honest on $\Theta_\Delta$ at level
$1-\alpha\in(1/2,1)$. Under $Q'$, the probabilities of missing
$t'$ and $t$ are at most $\alpha$ and $\alpha+\TV(Q,Q')$,
respectively. Whenever both targets are covered, the diameter
is at least $d$. A union bound, expectation under $Q'$, and
the infimum over honest regions give
\begin{equation}\label{eq:honesty-lower}
 \mathfrak R_{N,T}(\alpha;\Theta_\Delta)
 \geq d[1-2\alpha-\TV(Q,Q')]_+,
\end{equation}
where $[x]_+=\max\{x,0\}$.

Take $P=P_{s,0}$ and $P'=P_{s,\eta}$. For $0<s\leq s_0$ and
$|\eta|\leq\eta_0$, Equations~\eqref{eq:chi} and~\eqref{eq:producttv} give
\[
 \TV(Q,Q')\leq C_{\rm TV}\sqrt N\,|\eta|s^m.
\]
Fix $\sqrt N\,\eta s^m=\gamma$ for a small $\gamma>0$.
The target distance is then of order
$s\eta=\gamma/(\sqrt N\,s^{m-1})$, which increases as $s$ decreases.
The constraint $\eta\leq\eta_0$ requires
$s\geq(\gamma/\eta_0)^{1/m}N^{-1/(2m)}$.
To meet the separation threshold in both dictionaries, it
suffices to have $c_{\rm sep}s\geq\Delta$, where $c_{\rm sep}$
is the lower constant in Equation~\eqref{eq:sep-path-gap}.

Fix $a\geq\max\{1,c_{\rm sep}^{-1}\}$ and set
\begin{equation}\label{eq:sep-choice}
 s=a\max\{\Delta,N^{-1/(2m)}\},\qquad
 \eta=\frac{\gamma}{\sqrt N\,s^m}.
\end{equation}
Take $\Delta_0=s_0/(2a)$ and choose an integer $N_0\geq1$ with
$N_0^{-1/(2m)}\leq\Delta_0$, both independently of $\alpha$.
For $0\leq\Delta\leq\Delta_0$, $N\geq N_0$, and
$0<\gamma\leq a^m\eta_0$, we have
\[
 s\leq s_0/2,\qquad c_{\rm sep}s\geq\Delta,\qquad
 0<\eta\leq\gamma/a^m\leq\eta_0.
\]
Both models thus belong to $\Theta_\Delta$ and
$\TV(Q,Q')\leq C_{\rm TV}\gamma$.
For every target, Equation~\eqref{eq:lowersep} gives
\[
 d_T\asymp s\eta
 =\frac{\gamma}{a^{m-1}}r_N(\Delta).
\]
When $\Delta\leq N^{-1/(2m)}$, the perturbation $\eta=\gamma/a^m$
is fixed and the target distance is of order $N^{-1/(2m)}$.
When $\Delta>N^{-1/(2m)}$, the separation threshold sets the
scale $s=a\Delta$, and the target distance is of order
$N^{-1/2}\Delta^{-(m-1)}$.

\begin{proof}[Proof of the lower bounds in Theorem~\ref{thm:minimax}]
For estimation, choose $\gamma>0$ with $\gamma\leq a^m\eta_0$
and $C_{\rm TV}\gamma\leq1/2$. The two-point estimation bound
gives $R^{\rm est}_{N,T}(\Theta_\Delta)\geq d_T/4\geq c r_N(\Delta)$.

For each fixed $\alpha\in(0,1/2)$, choose $\gamma$ in
Equation~\eqref{eq:sep-choice} small enough that
$\gamma\leq a^m\eta_0$ and $C_{\rm TV}\gamma\leq(1-2\alpha)/2$.
Equation~\eqref{eq:honesty-lower} gives
\[
 \mathfrak R_{N,T}(\alpha;\Theta_\Delta)
 \geq \tfrac12(1-2\alpha)d_T
 \geq c_\alpha r_N(\Delta).
\]
Together with the upper bounds in Section~\ref{sec:confidence},
these inequalities prove Equations~\eqref{eq:sep-est-minimax}
and~\eqref{eq:sep-conf-minimax}, including $\Delta=0$.
\end{proof}

\subsection{Sample complexity}

\begin{proof}[Proof of Corollary~\ref{cor:sample-complexity}]
Both minimax risks in Theorem~\ref{thm:minimax} are nonincreasing
in $N$ and $\Delta$. A procedure can ignore extra recordings,
and increasing $\Delta$ restricts the parameter class. A region
honest on the larger class remains honest on the smaller one.
For the diameter risk, fix $\alpha\in(0,1/2)$.

For $N\leq N_0$ and $0\leq\Delta\leq\Delta_0$, each risk is
therefore at least its value at $(N_0,\Delta_0)$, which is
positive by Theorem~\ref{thm:minimax}. Thus sufficiently small
$\tau$ requires $N>N_0$ uniformly over this range of $\Delta$.

By Equation~\eqref{eq:sep-rate-function},
\[
 r_N(\Delta)\leq\tau
 \quad\Longleftrightarrow\quad
 N\geq\tau^{-2}\bigl(\max\{\Delta,\tau\}\bigr)^{-2(m-1)}.
\]
For any fixed $\lambda>0$, replacing $\tau$ by $\lambda\tau$
changes the threshold by at most a constant factor, uniformly
in $\Delta$. When $\lambda\tau\leq\Delta_0$, the smallest scaled
threshold occurs at $\Delta=\Delta_0$ and equals
$(\lambda\tau)^{-2}\Delta_0^{-2(m-1)}$. This quantity tends to
infinity as $\tau\downarrow0$, so the scaled threshold exceeds
$N_0$ uniformly over $0\leq\Delta\leq\Delta_0$ for sufficiently
small $\tau$.

Applying the equivalence to the two-sided bounds in
Equations~\eqref{eq:sep-est-minimax} and~\eqref{eq:sep-conf-minimax}
and allowing for integer rounding proves
Equation~\eqref{eq:sep-sample-complexity} and the same sample-size
order for honest regions. The procedures in
Theorem~\ref{thm:separation} attain these orders.
\end{proof}

\subsection{Distinguishability along moment-matched paths}

The minimax lower bounds used only an upper bound on the
divergence. To show that this bound is sharp along the constructed
paths, we first bound the cosine discrepancy from below.

For any two models $\vartheta,\vartheta'\in\Theta$, write
$\rho_X=\rho_X(\calX,\calX')$.
Equation~\eqref{eq:inverse} gives $\delta_b\geq c_1\rho_X^m$.
When $\Delta_X(D)>0$, Equation~\eqref{eq:sep-inverse} also gives
$\delta_b\geq c_2\rho_X\Delta_X(D)^{m-1}$. Combining these bounds,
we obtain
\begin{equation}\label{eq:feature-distinguishability}
 \delta_b\geq
 c\rho_X\max\{\rho_X,\Delta_X(D)\}^{m-1}.
\end{equation}
At a fixed recovery distance $\rho_X>0$, this lower bound
scales as $\rho_X^m$ for $\Delta_X(D)\leq\rho_X$ and as
$\rho_X\Delta_X(D)^{m-1}$ for $\Delta_X(D)>\rho_X$.

Since the cosine takes values in $[-1,1]$, we have
$\delta_b\leq 2\TV(P_\vartheta,P_{\vartheta'})$.
Equation~\eqref{eq:feature-distinguishability} therefore also
bounds $\TV(P_\vartheta,P_{\vartheta'})$ from below up to a
constant factor. The following corollary shows that the
moment-matched pairs attain this order for both quantities.
It also identifies the limit of the normalized divergence
plotted in Section~\ref{sec:numerical} for fixed $\eta$.

\begin{corollary}[Sharp divergence order along moment-matched paths]\label{cor:sharpchi}
For the frequency bank in Section~\ref{sec:frame}, uniformly over
$0<s\leq s_0$ and $0<|\eta|\leq\eta_0$,
\begin{align}
 \|b(\vartheta_{s,0})-b(\vartheta_{s,\eta})\|_\infty
 &\asymp\TV(P_{s,0},P_{s,\eta})\asymp|\eta|s^m,\nonumber\\
 \chi^2(P_{s,0},P_{s,\eta})&\asymp\chi^2(P_{s,\eta},P_{s,0})
 \asymp\eta^2s^{2m}.\label{eq:sep-sharp-chi}
\end{align}
Now fix any $\eta\ne0$ for which $q(z)+\eta$ has $m$ distinct real
roots. Use these roots in Equation~\eqref{eq:path}. As $s\downarrow0$,
the feature discrepancy and total variation distance are both of
order $s^m$, and
\[
 \lim_{s\downarrow0}\frac{\chi^2(P_{s,0},P_{s,\eta})}{s^{2m}}
 =\lim_{s\downarrow0}\frac{\chi^2(P_{s,\eta},P_{s,0})}{s^{2m}}
 =L_\chi\in(0,\infty).
\]
The constants in this fixed-perturbation statement may depend on $\eta$.
\end{corollary}
\begin{proof}
\emph{Uniform bounds.}
Write $\delta_b=\|b(\vartheta_{s,0})-b(\vartheta_{s,\eta})\|_\infty$
and $\rho_X=\rho_X(\calX(\vartheta_{s,0}),\calX(\vartheta_{s,\eta}))$.
Boundedness of the cosines and Cauchy--Schwarz give
\[
 \delta_b\leq 2\TV(P_{s,0},P_{s,\eta})
 \leq\sqrt{\chi^2(P_{s,0},P_{s,\eta})}
\]
and likewise with the laws interchanged. Conversely,
Equations~\eqref{eq:feature-distinguishability}, \eqref{eq:sep-path-gap}, and
\eqref{eq:lowersep} give
\[
 \delta_b\geq c\,\rho_X\Delta_X(D_{s,0})^{m-1}\geq c'|\eta|s^m.
\]
Together with Equation~\eqref{eq:chi}, this proves
Equation~\eqref{eq:sep-sharp-chi}.

\emph{Fixed perturbation.}
Since $q$ and $q+\eta$ share no root, every cross-dictionary
angular gap is of order $s$. For small $s>0$ these gaps are below
$\pi/2$, so $\rho_X\asymp s$ and Equation~\eqref{eq:inverse} gives
$\delta_b\geq c s^m$.

Even for $|\eta|>\eta_0$, Newton's identities give
Equation~\eqref{eq:match}. Only $s$-derivatives are needed here.
Since $C_A(0,\eta)=C_A(0,0)$ for every $A$, the Fourier inversion
and whitening arguments of Section~\ref{sec:density} apply for
$|s|\leq s_1(\eta)$ with $s_1(\eta)>0$ sufficiently small.
The whitened densities $f_{s,0},f_{s,\eta}$ thus agree through order $m-1$
at zero, with $m$th derivatives bounded by $CG(z)$ as in
Equation~\eqref{eq:envelope}.
Taylor's theorem gives
\[
 \frac{f_{s,0}(z)-f_{s,\eta}(z)}{s^m}\longrightarrow
 \Delta_m(z)=\frac{1}{m!}
 \left.\partial_s^m(f_{s,0}(z)-f_{s,\eta}(z))\right|_{s=0}
\]
pointwise as $s\downarrow0$, with the quotient bounded by $CG(z)$.
Both densities converge to $f_{0,0}(z)=f_{0,\eta}(z)>0$ and are
bounded below by $c e^{-2\|z\|_2^2/3}$ on $|s|\leq s_1(\eta)$.
The integrable bound in Equation~\eqref{eq:chi} applies to both
normalized integrands. Dominated convergence gives
\[
 L_\chi=\int_{\R^n}\frac{\Delta_m(z)^2}{f_{0,0}(z)}\,dz<\infty.
\]
Since $\chi^2(P_{s,0},P_{s,\eta})\geq\delta_b^2\geq c^2s^{2m}$ for small $s>0$,
we have $L_\chi>0$. The same inequalities give
$\delta_b\asymp\TV(P_{s,0},P_{s,\eta})\asymp s^m$.
\end{proof}

The same feature bounds hold for the larger bank in
Section~\ref{sec:numerical}. Adding frequencies cannot decrease
$\delta_b$, which remains bounded by twice the total variation distance.

To express the divergence in terms of distance and separation,
combine Equation~\eqref{eq:sep-sharp-chi} with
Equations~\eqref{eq:sep-path-gap} and~\eqref{eq:lowersep}. Uniformly
for $0<s\leq s_0$ and $0<|\eta|\leq\eta_0$, we obtain
\begin{equation}\label{eq:sep-information}
 \chi^2(P_{s,0},P_{s,\eta})\asymp
 \rho_X(\calX(\vartheta_{s,0}),\calX(\vartheta_{s,\eta}))^2
 \Delta_X(D_{s,0})^{2(m-1)}.
\end{equation}
Section~\ref{sec:numerical} varies $\eta$ with $s$ to hold the
recovery distance $\rho_X$ fixed over a range of separations.
Equation~\eqref{eq:sep-information} gives the reference exponent
$2(m-1)$ for these comparisons along the moment-matched paths.

\section{Numerical study of conditioning and resolution}\label{sec:numerical}

We study two questions for the factor multiset $T=\calX$.
How does moment cancellation affect our ability to distinguish
nearby dictionaries? At a fixed recovery distance $\rho_X$,
how much does greater factor separation improve distinguishability?
We compare population cosine means and the laws of single
recordings, then use the two-point bounds of Section~\ref{sec:diam-lower}
to quantify the implications for sample size.

\subsection{Experimental setup}

We use $n=2$ sensors and $m\in\{2,3,4,5\}$ unit-gain atoms.
The baseline has $p=0.3$ and $\Sigma_\epsilon=0.5I$. Three variants
change one parameter at a time to $p=0.15$, $\Sigma_\epsilon=I$, or
$\Sigma_\epsilon=\left(\begin{smallmatrix}0.5&0.2\\0.2&0.5\end{smallmatrix}\right)$.
Within each pair, both dictionaries share the same $p$ and
$\Sigma_\epsilon$.

For $n=2$, any $Q=4m+1$ nodes of $\mathcal G$ suffice
(Section~\ref{sec:frame}). We compute $\delta_b$ on all
$M=2m(m+1)+1$ nodes. At each node we evaluate
Equation~\eqref{eq:suppcf} at the $2K-1$ radial frequencies
of Equation~\eqref{eq:cos} with $c_{\rm rad}=0.4$.
This gives $91$, $375$, $1271$, and $3843$ features for
$m=2,3,4,5$, respectively. For $m=3$, we use $375$ features,
while $195$ suffice by Equation~\eqref{eq:count}.

\begin{figure}[!htb]
 \centering\includegraphics[width=\linewidth]{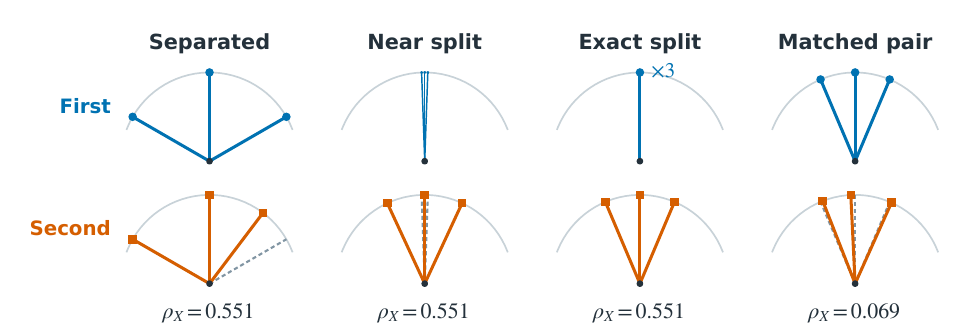}
 \caption{Dictionary pairs at $m=3$ and $s=0.4$. Both dictionaries
 in each column are rotated together for display. Dotted rays mark
 the initial directions. At this common angular scale, $\rho_X$
 is $0.069$ for the matched pair and $0.551$ for the other three.}
 \label{fig:geometry}
\end{figure}

Each angle $a$ in Table~\ref{tab:paths} represents the column
$(\cos a,\sin a)^\top$. Set $h_j=-1+2(j-1)/(m-1)$ for
$1\leq j\leq m$. Write $h(\eta)=(h_j(\eta))_{j=1}^m$ for the
ordered roots of $\prod_j(z-h_j)+\eta$ from Section~\ref{sec:lower}.
The matched pair uses $h=h(0)$ and $h(\eta_m)$, where
\[
 (\eta_2,\eta_3,\eta_4,\eta_5)=(0.25,0.12,0.06,0.025).
\]
In each case the roots are real, simple, and distinct from all $h_j$.
Figure~\ref{fig:geometry} illustrates why a common angular scale
$s$ can give different recovery distances across paths.

\begin{table}[!htb]
\centering
\caption{Angle vectors for the four paths. Here
$\zeta_j=(j-1)\pi/m$ for $1\leq j\leq m$, $e_1$ is the first
coordinate vector in $\R^m$, and $0$ is the zero vector.}
\label{tab:paths}
\smallskip
\begin{tabular}{lccl}
\toprule
Path & First & Second & Change \\
\midrule
Separated & $\zeta$ & $\zeta+se_1$ & Rotate one atom \\
Near split & $0.035h$ & $(0.035+s)h$ & Widen a narrow cluster \\
Exact split & $0$ & $sh$ & Split coincident atoms symmetrically \\
Matched pair & $sh$ & $sh(\eta_m)$ & Match power sums through degree $m-1$ \\
\bottomrule
\end{tabular}
\end{table}

\subsection{Moment cancellation and inverse sensitivity}

We measure inverse sensitivity along each path by the secant
ratio $\rho_X/\delta_b$, the factor distance per unit change
in the population cosine means.

For the matched pair at fixed $\eta_m$,
Corollary~\ref{cor:sharpchi} gives $\delta_b\asymp s^m$ and
$\chi^2(P_{s,0},P_{s,\eta_m})\asymp s^{2m}$ as $s\downarrow0$.
Since $\rho_X\asymp s$, this path attains the exponent $1/m$
in Theorem~\ref{thm:main}(i), and the ratio grows as $s^{1-m}$.

We evaluate all four paths at
$s\in\{0.025,0.04,0.063,0.1,\allowbreak 0.16,0.25,0.4\}$
and fit log--log slopes by least squares on the four smallest scales.
Across four settings and four values of $m$, this gives $448$
feature discrepancies. For the $112$ matched pairs, we also compute
the forward and reverse Pearson divergences
$\chi^2(P_{s,0},P_{s,\eta_m})$ and $\chi^2(P_{s,\eta_m},P_{s,0})$.\footnote{For every pair considered in the Pearson calculations,
optimal relabeling gives
$\|C_A-C'_A\|_{\op}\leq m\rho_X<0.30
\leq\lambda_{\min}(\Sigma_\epsilon)$
for every activation pattern $A$.
Thus $C_A\prec 2C'_A$ and $C'_A\prec 2C_A$,
ensuring finite Pearson divergences in both directions
by Gaussian integration and Cauchy--Schwarz.
Relative differences were below $10^{-6}$ under grid
refinement and below $10^{-8}$ in selected same-grid
comparisons with $60$-digit arithmetic.
Computational details are provided in the accompanying repository.}

\begin{figure}[!htb]
 \centering\includegraphics[width=\linewidth]{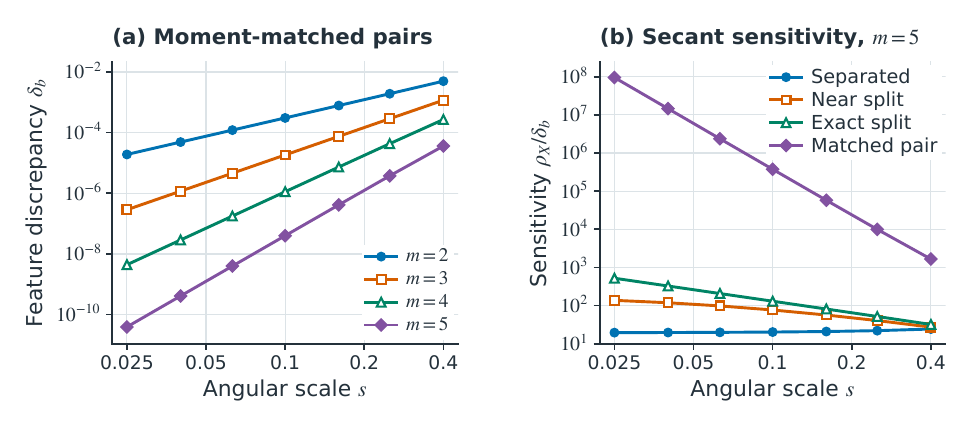}
 \caption{Baseline conditioning as $s$ decreases. (a) For matched
 pairs, $\delta_b$ decays approximately as $s^m$. (b) At $m=5$,
 $\rho_X/\delta_b$ rises fastest along the matched path.}
 \label{fig:population}
\end{figure}

\begin{table}[!htb]
\centering
\caption{Baseline log--log slopes against $s$ for $s\leq0.1$.
For matched pairs the reference slopes are $m$ for $\delta_b$ and
$2m$ for forward Pearson divergence.}
\label{tab:popslopes}
\smallskip
\begin{tabular}{rccccc}
\toprule
 & \multicolumn{4}{c}{Feature discrepancy $\delta_b$} & Pearson \\
$m$ & Separated & Near split & Exact split & Matched & (matched) \\
\midrule
2 & 0.971 & 1.419 & 2.000 & 2.000 & 3.950\\
3 & 0.972 & 1.418 & 1.999 & 3.000 & 5.938\\
4 & 0.973 & 1.419 & 2.000 & 3.998 & 7.934\\
5 & 0.974 & 1.419 & 2.000 & 4.996 & 9.909\\
\bottomrule
\end{tabular}
\end{table}

\Needspace{3\baselineskip}
The feature slope is near one for a single rotation and near two
for the exact split, where symmetry cancels the linear term
(Table~\ref{tab:popslopes}). For the near split, the second angular
power sum changes by $(0.07s+s^2)\sum_j h_j^2$. The linear and
quadratic terms balance at $s=0.07$, inside the fitting window.
Over these four scales the change in the power sum has a fitted
slope of $1.419$, close to the baseline slopes for $\delta_b$.

Matching the first $m-1$ angular power sums produces a steeper
decay than the exact split for $m>2$. Across all four settings,
the matched feature slopes differ from $m$ by less than $0.01$.
At $m=5$ and $s=0.04$, the baseline
sensitivities are $19.7$ for one rotation, $118$ for the near split,
and $326$ for the exact split. The matched pair reaches
$1.46\times10^7$, about $4.47\times10^4$ times the exact-split
value (Figure~\ref{fig:population}).

\begin{figure}[!htb]
 \centering\includegraphics[width=\linewidth]{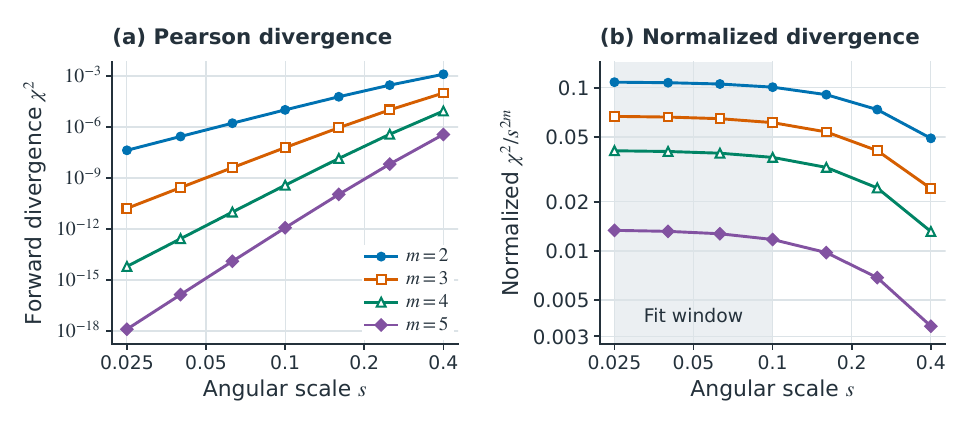}
 \caption{Matched pairs in the baseline setting. (a) Forward Pearson
 divergence $\chi^2(P_{s,0},P_{s,\eta_m})$. (b) Its ratio to $s^{2m}$ flattens at
 small $s$, consistent with the positive finite limit in
 Corollary~\ref{cor:sharpchi}. Shading marks the fitting window in
 Table~\ref{tab:popslopes}.}
 \label{fig:raw}
\end{figure}

The cancellation also appears in the full observation laws
(Figure~\ref{fig:raw}). Across all four settings, the fitted
Pearson slopes in both directions differ from $2m$ by less than $0.10$.

\subsection{Varying separation at fixed recovery distance}

Along the matched path at fixed $\eta_m$, varying $s$ changes
both the reference separation $\Delta_{\rm ref}=\Delta_X(D_{s,0})$
and the recovery distance $\rho_X$. To compare separations at
a common distance, we fix $\rho_X$ and solve for $\eta>0$ at
each $s$ by a one-dimensional root search. The first $m-1$
angular power sums still agree by Equation~\eqref{eq:match}.

Let $\rho_{0,m}$ be the factor distance at $s=0.06$ and
$\eta=\eta_m/2$. We use the grid
\[
 s\in\{0.06,0.08,0.10,0.13,0.16,0.20\},\qquad
 \rho_X\in\{\rho_{0,m}/4,\rho_{0,m}/2,\rho_{0,m}\}.
\]
At each prescribed distance, forward Pearson divergence increases
with reference separation across all six scales in every setting.

For each $m$ and setting, we fit
\[
 \log\chi^2(P_{s,0},P_{s,\eta})\approx \beta_0+\beta_\rho\log\rho_X
       +\beta_\Delta\log\Delta_{\rm ref}
\]
by least squares on the $12$ pairs with $s\leq0.13$.
Equation~\eqref{eq:sep-information} gives the reference exponents
$(2,2(m-1))$ along these paths. The fitted slopes depend on
the finite grid. Across the $16$ fits,
$\beta_\rho$ ranges from $1.976$ to $2.024$ and $\beta_\Delta$
falls $0.020$ to $0.219$ below $2(m-1)$.
Table~\ref{tab:sep-fits} reports the baseline fits.

\begin{table}[!htb]
\centering
\caption{Reference and fitted exponents of the forward Pearson
divergence in the baseline setting ($s\leq0.13$).}
\label{tab:sep-fits}
\smallskip
\begin{tabular}{rcccc}
\toprule
 & \multicolumn{2}{c}{Recovery distance ($\beta_\rho$)}
 & \multicolumn{2}{c}{Reference separation ($\beta_\Delta$)}\\
$m$ & Reference & Fitted & Reference & Fitted\\
\midrule
2 & 2 & 1.978 & 2 & 1.901\\
3 & 2 & 1.997 & 4 & 3.861\\
4 & 2 & 2.024 & 6 & 5.819\\
5 & 2 & 1.991 & 8 & 7.797\\
\bottomrule
\end{tabular}
\end{table}

We also examine the normalized divergence
\[
 \frac{\chi^2(P_{s,0},P_{s,\eta})}
      {\rho_X^2\Delta_{\rm ref}^{2(m-1)}}.
\]
Within each group of $12$ pairs used for a fit, its largest
value is at most $1.21$ times its smallest value.

Figure~\ref{fig:sep-study}(a) shows the four scales used for the
baseline fits. For three sources, increasing $s$ from $0.06$ to
$0.13$ multiplies $\Delta_{\rm ref}$ by $2.16$ and the divergence
by about $19.6$ to $19.7$ across the three distances. For five
sources, a $2.17$-fold increase in $\Delta_{\rm ref}$ raises the
divergence by factors of about $410$, $411$, and $417$ in order
of increasing distance.

\subsection{A two-point lower bound on sample size}

How many recordings are needed for an honest region to have
expected diameter smaller than a prescribed fraction of $\rho_X$?
Consider two models in $\Theta_\Delta$ with laws $P,P'$ and
factor distance $\rho_X>0$. For $0<\alpha<1/2$,
Equations~\eqref{eq:producttv} and~\eqref{eq:honesty-lower} give
\begin{equation}\label{eq:pairbound}
 \mathfrak R_{N,\calX}(\alpha;\Theta_\Delta)\geq
 \rho_X\bigl[1-2\alpha-\sqrt{N\chi^2(P,P')/2}\bigr]_+.
\end{equation}
At $95\%$ confidence ($\alpha=0.05$), a worst-case expected
diameter strictly below $0.45\rho_X$, half of $(1-2\alpha)\rho_X$,
requires
\[
 N>N_{0.45}:=\frac{2(0.90-0.45)^2}{\chi^2(P,P')}
 =\frac{0.405}{\chi^2(P,P')},\qquad 0<\chi^2(P,P')<\infty.
\]

For local matched pairs, Equation~\eqref{eq:sep-information}
gives $N_{0.45}\asymp\rho_X^{-2}\Delta_{\rm ref}^{-2(m-1)}$.
The separation exponent agrees with that in the separated
regime of Corollary~\ref{cor:sample-complexity}.
Equation~\eqref{eq:pairbound} also applies beyond this local regime.

For $m=5$ in the baseline setting, we fix $\rho_X\simeq0.0149737$,
the distance at $s=0.1$ and $\eta=\eta_5=0.025$. We adjust $\eta$
to maintain this distance and match the first four angular power
sums on the wider grid
\[
 s\in\{0.1,0.15,0.2,0.3,0.4,0.6,0.8,1,2\pi/5\}.
\]

\begin{figure}[!htb]
 \centering\includegraphics[width=\linewidth]{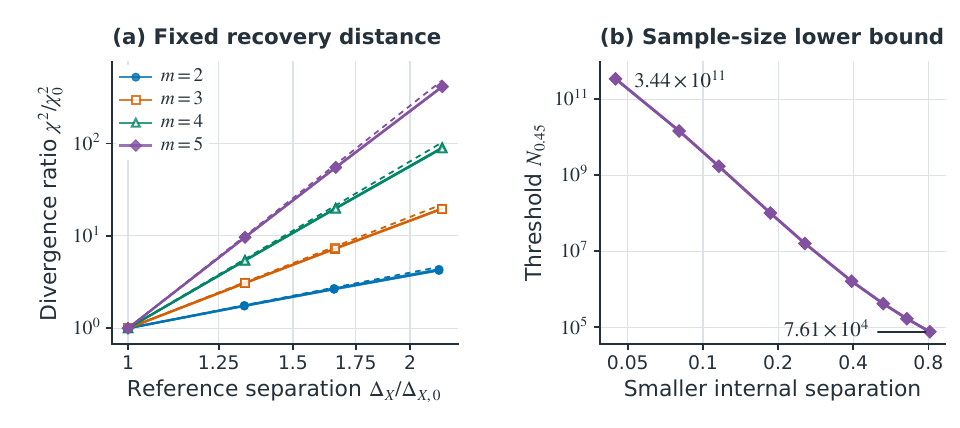}
 \caption{Baseline comparisons at fixed $\rho_X$.
 (a) Reference separation $\Delta_{\rm ref}$ and forward Pearson
 divergence, each normalized by its value at $s=0.06$ on the same
 curve. The three curves per $m$ nearly coincide over the four
 fitted scales. Dashed lines have slope $2(m-1)$.
 (b) Estimated two-point threshold $N_{0.45}$ against the smaller
 internal separation $\Delta_{\rm pair}$ for $m=5$ and
 $\rho_X\simeq0.0149737$ at $95\%$ confidence.}
 \label{fig:sep-study}
\end{figure}

For the lower bound, both models must belong to $\Theta_\Delta$.
The largest admissible class threshold for a given pair is therefore
\[
 \Delta_{\rm pair}
 =\min\{\Delta_{\rm ref},\Delta_X(D_{s,\eta})\}.
\]
As $\Delta_{\rm pair}$ rises from $0.0447$ to $0.8109$,
forward Pearson divergence increases
from $1.176\times10^{-12}$ to $5.324\times10^{-6}$.
The numerical estimate of $N_{0.45}$ falls from
$3.44\times10^{11}$ to $7.61\times10^4$, a factor of
$4.53\times10^6$ (Figure~\ref{fig:sep-study}(b)). This factor
compares the necessary thresholds from two individual pairs.
Achieving the target uniformly over each class may require
many more recordings.

\section{Discussion}\label{sec:discussion}

\subsection{Sensor geometry and statistical resolution}

Why can the worst-case rate be as slow as $N^{-1/6}$ for three sources?
In the vibration example of Section~\ref{sec:intro}, changing the
sign of $s$ swaps two columns. Each cosine mean is therefore even
in $s$. For fixed $p$ and $\Sigma_\epsilon$, the sensor difference
in Equation~\eqref{eq:intro-differential} still reveals a quadratic
change in variance,
\[
 \operatorname{Var}(Y_{i,2}-Y_{i,1})
 =\operatorname{Var}(\epsilon_{i,2}-\epsilon_{i,1})+2ps^2.
\]

For $m=3$, the two angle triples in Section~\ref{sec:lower} match
both the sum and the sum of squares, so their cosine means agree
through second order in $s$. Table~\ref{tab:popslopes} illustrates
the quadratic change for an exact split and the cubic change for
a matched pair. With positive definite noise and a fixed small
$\eta\ne0$, the matched pair has $\rho_X\asymp s$ and one-recording
Pearson divergence of order $s^6$ (Equation~\eqref{eq:lowersep}
and Corollary~\ref{cor:sharpchi}).
At $s=cN^{-1/6}$, Equation~\eqref{eq:producttv} gives
\[
 \TV\bigl(P_{s,0}^{\otimes N},P_{s,\eta}^{\otimes N}\bigr)
 \leq Cc^3.
\]
Choosing $c>0$ sufficiently small that $Cc^3\leq 1/2$ gives
the estimation lower bound of order $N^{-1/6}$.
For the expected diameter of honest confidence regions at
level $1-\alpha>1/2$, choosing $Cc^3\leq(1-2\alpha)/2$
gives the same lower-bound order by
Equation~\eqref{eq:honesty-lower}.

How much could better sensor placement save?
If $\calS$ contains a positive definite matrix,
Corollary~\ref{cor:sample-complexity} gives, for each target $T$
and uniformly for $0\leq\Delta_1\leq\Delta_2\leq\Delta_0$ and
sufficiently small $\tau>0$,
\[
 \frac{N_{\star,T}(\tau,\Delta_1)}{N_{\star,T}(\tau,\Delta_2)}
 \asymp
 \left(\frac{\max\{\Delta_2,\tau\}}{\max\{\Delta_1,\tau\}}\right)^{2(m-1)}.
\]
For three sources, doubling the guaranteed separation from
$\tau/2$ to $\tau$ leaves the sample-size scale unchanged.
Doubling it from $2\tau$ to $4\tau$ divides that scale by
$2^{2(3-1)}=16$.
The actual sample-size ratio is determined only up to
multiplicative constants.

These scales compare dictionary classes under common gain and
noise constraints. Moving a sensor can change both.
Figure~\ref{fig:sep-study}(a) compares matched pairs at fixed
recovery distance. The two-point lower bounds in panel~(b)
alone cannot predict the savings for a particular placement.

\subsection{Information retained by finite cosine means}

If $\calS$ contains a positive definite matrix, the same estimator
and honest confidence region based on $\widehat b$ attain the
full-sample minimax rates without knowing $\Delta$
(Theorems~\ref{thm:separation} and~\ref{thm:minimax}).
This holds uniformly for $0\leq\Delta\leq\Delta_0$ and sufficiently
large $N$. For expected diameter, the confidence level is fixed
in $(1/2,1)$.

At the population level, $\delta_b\leq2\TV(P_\vartheta,P_{\vartheta'})$
and Theorem~\ref{thm:main}(i) give a H\"older inverse bound with
exponent $1/m$ in total variation. This bound also holds for
singular noise covariance.
To see why the exponent is sharp when $\calS$ contains a
positive definite matrix, fix a small $\eta\ne0$ along the
matched path of Section~\ref{sec:lower}.
Equation~\eqref{eq:lowersep} and Corollary~\ref{cor:sharpchi} give
\[
 \rho_X\asymp s,\qquad
 \TV(P_{s,0},P_{s,\eta})\asymp s^m.
\]
Since every bounded measurable function $f$ satisfies
\[
 |\E_P f-\E_{P'} f|
 \leq2\|f\|_\infty\TV(P,P'),
\]
a uniform inverse bound with exponent $\beta>1/m$ based on
the means of finitely many fixed bounded measurable functions
would imply $s\leq Cs^{m\beta}$ as $s\downarrow0$, which is
impossible. Thus no such finite bank can improve the uniform
H\"older exponent for dictionary recovery.

By Theorem~\ref{thm:main}(i), $b(\vartheta)$ identifies $\calX$
and $p$. The full law then gives
\[
 \Sigma_\epsilon
 =\operatorname{Cov}_\vartheta(Y)-p\sum_{j=1}^m X_j.
\]
How much of $\Sigma_\epsilon$ does $b(\vartheta)$ identify?

With $\calX$ and $p$ known, Equations~\eqref{eq:suppcf},
\eqref{eq:cos}, and~\eqref{eq:frame} determine the values of
\[
 H(t)v(t)^\top\Sigma_\epsilon v(t)
 =\sum_{i,j=1}^n(\Sigma_\epsilon)_{ij}t^{i+j-2}
\]
at $Q\geq 2n-1$ distinct nodes. The coefficients of this
polynomial, which are the anti-diagonal sums of
$\Sigma_\epsilon$, are therefore uniquely determined.
For $n=2$, symmetry then determines the entire matrix.
For $n\geq3$, let $A$ have $A_{13}=A_{31}=1$, $A_{22}=-2$,
and zeros elsewhere. Replacing $\Sigma_\epsilon$ by
$\Sigma_\epsilon+aA$ preserves all these sums and hence
$b(\vartheta)$ whenever the perturbed covariance is admissible.
Equal population means can nevertheless lead to different laws of $\widehat b$.\footnote{
For measured frequencies $\omega,\omega'$ from
distinct nodes $t,t'$, independence across recordings and the
cosine product identity give
\[
 \operatorname{Cov}(\widehat b_\omega,\widehat b_{\omega'})
 =\frac{b_{\omega+\omega'}+b_{\omega-\omega'}
        -2b_\omega b_{\omega'}}{2N}.
\]
Since $w(t)^\top A w(t')=(t-t')^2$, we have
$\omega^\top A\omega'\ne0$.
Under the perturbation above, $b_{\omega\pm\omega'}$ is
multiplied by $\exp(\mp a\,\omega^\top A\omega')$.
Both means are positive, so their sum is strictly convex
in $a$. If $\Sigma_\epsilon\pm aA$ are both admissible for
some $a>0$, at least one sign changes this covariance for
every $N\geq1$.}

\subsection{Scope and computational limits}

Standard Gaussian amplitudes fix the gain scale. Known $m$ and a
shared activation probability allow us to recover $p$ and invert
equal-weight power sums. It remains to determine which of our
stability and minimax guarantees extend to unknown $m$, heterogeneous
activation probabilities, or non-Gaussian amplitudes or noise.

Our rates treat $m,n$ as fixed. Poor grid conditioning, a small
all-inactive probability $(1-p)^m$, and moment inversion can inflate
the constants. Computing $\widehat b$ takes one pass, but the
bank grows exponentially with $m$ and the net can be large.
A measurable fit retains the estimation rate if its discrepancy
is within $O(N^{-1/2})$ of the global minimum for every sample
(Section~\ref{sec:pointupper}).
Local optimality alone does not control this gap.

\subsection{Certifying a fitted dictionary}

For fixed $N$, can we certify an estimate $\widehat T\in T(\Theta)$
using the same recordings that produced it?
Fix a tolerance $\tau>0$ and a confidence level
$1-\alpha\in(0,1)$.
For any measurable estimate, define
\[
 U_N(\widehat T)=\max_{\vartheta'\in\widehat\Theta_N}
 \rho_T(\widehat T,T(\vartheta')),
\]
with $U_N=+\infty$ if $\widehat\Theta_N=\emptyset$.
The compact graph argument of Section~\ref{sec:confidence}, with
the center as an additional variable, gives measurability.
Whenever $T(\vartheta)\in\calC_N$, the estimation error is
at most $U_N(\widehat T)$.
By Theorem~\ref{thm:separation}(i), certifying only when
$U_N(\widehat T)\leq\tau$ gives
\[
 \sup_{\vartheta\in\Theta} P_\vartheta^{\otimes N}
 \bigl\{U_N(\widehat T)\leq\tau,\,
 \rho_T(\widehat T,T(\vartheta))>\tau\bigr\}\leq\alpha.
\]
This bounds the probability of issuing an incorrect certificate.
The error probability conditional on issuing one can be larger.

For a fit $\widetilde\vartheta\in\widehat\Theta_N$ with dictionary
$\widetilde D$, we can bound $U_N$ without maximizing over the
entire feasible set. The feature discrepancy between the fit
and any retained model is at most $2h_N$.
Writing $\widetilde\Delta=\Delta_X(\widetilde D)$ and applying
Theorem~\ref{thm:main} with the fit as the first argument gives,
for $\widetilde\Delta>0$,
\[
 U_N(T(\widetilde\vartheta))
 \leq C_{\rm inv}
 \min\left\{(2h_N)^{1/m},\,
       \frac{2h_N}{\widetilde\Delta^{m-1}}\right\}.
\]
At $\widetilde\Delta=0$, the first bound still holds.
The separation entering this bound can be computed directly
from the fitted dictionary. Even a local optimum can be
certified if it lies in the confidence band and the bound
is at most $\tau$.
Practical use requires a sufficiently tight, computable upper
bound on $C_{\rm inv}$ from Section~\ref{sec:confidence}.

An inconclusive result may prompt the collection of additional
recordings. For repeated checks, fix sample sizes $N_k$ and
error levels $\alpha_k>0$ in advance with
$\sum_k\alpha_k\leq\alpha$.
Applying the certification rule at level $1-\alpha_k$ at
each check and taking a union bound limits the probability
of ever issuing an incorrect certificate to $\alpha$.
How can we retain this guarantee while keeping the expected
number of recordings small?

\Needspace{10\baselineskip}
\section{Conclusion}

For Bernoulli--Gaussian dictionaries, a fixed finite bank of
cosine means yields uniform H\"older inverse stability with
exponent $1/m$, even at collisions.
The resulting worst-case recovery rate is $N^{-1/(2m)}$.
If $\calS$ contains a positive definite covariance, moment-matched
dictionaries establish a matching lower bound for all procedures
using the full sample.

Greater separation improves both recovery accuracy and sample
complexity. For sufficiently small $\Delta>0$ and sufficiently
large $N$, the minimax rate improves from $N^{-1/(2m)}$ to
$N^{-1/2}\Delta^{-(m-1)}$ as the sampling scale $N^{-1/2}$
falls below $\Delta^m$.
For a prescribed accuracy $\tau>0$, the corresponding sample-size
scale is $\tau^{-2m}$ when $\Delta\leq\tau$ and
$\tau^{-2}\Delta^{-2(m-1)}$ when $\Delta>\tau$, uniformly for
sufficiently small $\Delta$ and $\tau$.

The separation-dependent Lipschitz bound requires separation
only of the true factors.
Consequently, the same minimum-distance estimator attains the
full-sample minimax rate in both regimes without knowing
$\Delta$. The confidence region adapts to separation in the
same way, maintaining uniform coverage for every $N\geq1$
and attaining the minimax expected diameter at any fixed
confidence level in $(1/2,1)$.

\Needspace{11\baselineskip}
\paperparagraph{Use of generative AI}
ChatGPT and Codex (OpenAI) assisted with selected steps in the mathematical derivations, supported checks of proof arguments, helped draft experimental code, and produced the Lean formalization. The author led the mathematical development and carried out the substantive verification of the derivations, proofs, and experimental code. The author reviewed and revised the AI-assisted material, made all final scientific decisions, and takes full responsibility for the work.

\paperparagraph{Data availability and formal verification}
All three theorems, four lemmas, and two corollaries in this paper
have corresponding machine-checked proofs in Lean~4.
Some formal proofs use alternative arguments, as documented
in the accompanying proof map.
The numerical experiments were validated separately.
The experimental code, numerical data, and Lean~4 formalization
are publicly available at
\par\noindent{\small\url{https://github.com/GJPengAtNchu/SeparationAdaptiveDictionaryCalibration}}\par
\bibliographystyle{plainurl}
\bibliography{references}
\end{document}